\pdfoutput=1
\documentclass{article}

\usepackage{icwm}

\usepackage[utf8]{inputenc}
\usepackage[T1]{fontenc}
\usepackage{hyperref}
\usepackage{url}
\usepackage{booktabs}
\usepackage{amsmath}
\usepackage{amsfonts}
\usepackage{amssymb}
\usepackage{nicefrac}
\usepackage{microtype}
\usepackage{graphicx}
\usepackage{subcaption}
\usepackage{xcolor}
\usepackage{natbib}
\usepackage{doi}
\usepackage{pgfplots}
\pgfplotsset{compat=1.18}
\usetikzlibrary{patterns}
\definecolor{jasperblue}{HTML}{257DE0}
\usepackage{placeins}

\graphicspath{{figures/}}
\definecolor{jas}{HTML}{257DE0}  \definecolor{jasL}{HTML}{9CC4F2}
\definecolor{g1}{HTML}{E4E4DF}   \definecolor{g2}{HTML}{CDCDC6}  \definecolor{g3}{HTML}{A8A8A0}  \definecolor{g4}{HTML}{6E6E69}

\newcommand{\method}{JASPER}

\newcommand{\sd}[1]{{\scriptsize $\pm$\,#1}}
\newcommand{\ns}[1]{\textcolor{gray}{#1}}

\title{\method{}: A JEPA World-Action Model That Acts on Its Imagined Future}

\author{
	Akash Karnatak$^{1}$ \quad Abhishek Parmar$^{1}$ \quad Anurag Maurya$^{2}$ \\
	$^{1}$Sentience Inc. \qquad $^{2}$Independent Researcher \\
}

\hypersetup{
pdftitle={JASPER: A JEPA World-Action Model That Acts on Its Imagined Future},
pdfsubject={cs.RO, cs.LG, cs.CV},
pdfauthor={Akash Karnatak, Abhishek Parmar, Anurag Maurya},
pdfkeywords={latent world models, JEPA, robot learning, flow matching, imitation learning},
}

\begin{document}
\maketitle

\begin{abstract}
	World-action models (WAMs) mostly use future prediction as a training signal and report limited benefit from imagining the future at test time. We argue that this stems from two design choices: frozen encoders, whose representations are not shaped by prediction, and action-conditioned predictors, which restrict imagination to the outcomes of candidate actions. We present \method{}, an end-to-end latent world-action model that jointly learns the encoder, an action-unconditioned future predictor, and a policy that attends to the imagined future while generating actions. \textbf{We show that explicit future prediction significantly improves closed-loop control when the world model is trained end-to-end with control-relevant representations.} For stable end-to-end learning, we identify two causes of feature collapse in flow-matching latent prediction and address them with clean-latent loss reweighting and a noised-input stop-gradient. Across 40 manipulation tasks, reading the imagined future improves success by up to 15 points over the same model with the future hidden, and \method{} outperforms an action-conditioned world-action model and Diffusion Policy on 34 tasks, with the highest average success among all compared methods.
\end{abstract}

\section{Introduction}
\label{sec:intro}

A capable visuomotor policy should anticipate how the world will evolve, not only map observations to actions. Reactive policies such as Diffusion Policy \citep{chi2023diffusionpolicy} generate actions directly from observations. They imitate demonstrations well, but can fail when small errors during execution lead to unfamiliar states. World-Action Models (WAMs) address this by jointly modeling future observations and actions. In practice, however, most WAMs use future prediction only as a training signal. FLARE \citep{zheng2025flare} and JEPA-WAM \citep{lin2026jepawam} align policy features with future latents during training and predict no future at test time. Fast-WAM \citep{yuan2026fastwam} can generate futures at test time, but reports limited benefit from doing so. The common view is therefore that future prediction helps by shaping representations, not by imagining the future during execution. We revisit this view and ask whether a policy can benefit from imagining the future while it acts.

We argue that two design choices limit the usefulness of future prediction for action generation. \textbf{(1) Frozen visual representations.} Most existing WAMs predict future observations in the latent space of frozen visual encoders, either reconstruction-trained VAEs \citep{kingma2014vae} or self-supervised encoders such as DINOv3 \citep{simeoni2025dinov3,deng2026dexworldmodel}. Since these encoders are trained independently of future prediction and downstream control, their representations are shaped by their pretraining objectives rather than the task-relevant dynamics needed for control. \textbf{(2) Action-conditioned prediction.} Joint-Embedding Predictive Architectures (JEPAs) \citep{lecun2022path} address the limitation of frozen representations by jointly learning the encoder and future predictor, allowing the latent space to adapt to task-relevant dynamics. Recent JEPA-based world models for control, such as LeWorldModel \citep{maes2026lewm} and LeWAM \citep{fu2026lewam}, adopt this end-to-end training approach. However, both use action-conditioned future prediction, requiring candidate actions as input to predict future states. While this enables model-based planning through test-time rollouts, it does not allow the world model to independently imagine future states that can guide direct policy generation. In contrast, we predict future states from visual history alone, allowing the policy to use imagined futures as guidance when generating actions.

\begin{figure}[t]
	\centering
	\includegraphics[width=\linewidth]{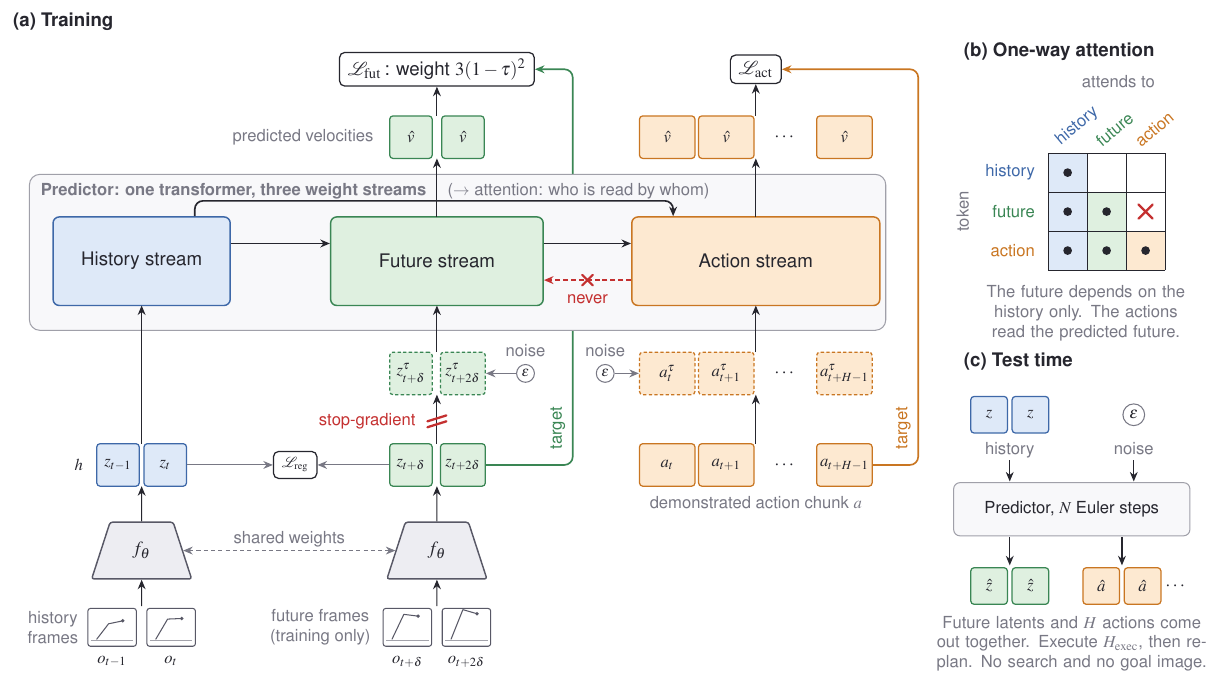}
	\caption{\textbf{\method{}.} \textbf{(a) Training.} A shared encoder embeds the history and future frames, and a three-stream transformer jointly denoises the future latents and the action chunk with flow matching. \textbf{(b) One-way attention.} Future tokens never attend to action tokens, while action tokens attend to the future tokens. \textbf{(c) Test time.} Future latents and actions are denoised together from noise, so the policy reads the imagined future at every step.}
	\label{fig:architecture}
\end{figure}

We present \method{} (Joint Action--State Prediction with Embedding Regularization), an end-to-end latent world-action model that imagines the future at test time and uses it to act. \method{} jointly learns the encoder, an action-unconditioned future predictor, and the policy in a three-stream Mixture-of-Transformers (Figure~\ref{fig:architecture}), with separate streams for visual history, future latents, and actions. The future latent stream attends to the history and to other future tokens, but never to action tokens. The action stream attends to both the history and the evolving future prediction. Imagination therefore is never conditioned on the actions. However, this formulation brings two challenges.

First, without action inputs, the same history can lead to multiple possible futures. A standard MSE regression loss would average these futures, potentially producing an unrealistic prediction. We therefore use flow matching \citep{lipman2023flowmatching} to generate concrete future latents rather than regress to their average. At test time, the model jointly generates future latents and actions from noise, without pixel decoding or search.

Second, jointly training the encoder and flow-matching predictor can lead to feature collapse, even with existing regularization techniques such as SIGReg \citep{balestriero2025lejepa}. We trace feature collapse to two issues. First, the flow-matching loss pulls features that cannot be predicted toward zero with a strength that does not weaken as they shrink, which makes collapse difficult to prevent with regularization alone. We address this with clean-latent loss reweighting, which removes this constant pull. Second, gradients through the noised future inputs provide a shortcut for reducing the loss by shrinking the features. We block this shortcut with a stop-gradient on the noised future inputs, while retaining gradients through the targets so the encoder can still learn control-relevant features. Together, these changes enable stable end-to-end representation learning without sacrificing the encoder's ability to learn from prediction.

We evaluate \method{} on 40 manipulation tasks: the 35 dynamic bimanual tasks of DOMINO, recovery from perturbations (peg insertion), contact-rich pushing (PushT), and precise insertion (ToolHang and Square). Hiding the imagined future from the policy at test time, while keeping future prediction as a training objective, lowers success from 50.5\% to 35.7\% on PushT and from 56.0\% to 42.0\% on peg insertion, and by up to 6 points on individual DOMINO tasks; on Square, where reacting to the current observation already suffices, the two are on par. \method{} improves over the action-conditioned LeWAM on 36 of the 40 tasks and over Diffusion Policy on 38, and more than doubles the success of Diffusion Policy on DOMINO. Replacing the learned latent with a frozen VAE latent lowers the average success from 36.1\% to 30.2\%. These results indicate that test-time imagination is useful when it is action-unconditioned and lives in a latent space learned for control.

Our contributions are threefold:
\begin{itemize}
    \item \textbf{Test-time imagination for control.} We show that imagining future states during action generation can improve closed-loop control. In \method{}, the policy uses the imagined future at every denoising step, which improves success by up to 15 points over the same model without access to it.

    \item \textbf{An end-to-end world-action model with action-unconditioned future prediction.} We introduce a three-stream transformer with one-way attention that jointly learns the visual encoder, future predictor, and policy.

    \item \textbf{Flow matching with a live target for joint-embedding prediction.} We introduce a training technique that prevents feature collapse while keeping the gradient through the prediction target. We combine clean-latent loss reweighting with a stop-gradient on the noised inputs.
    
\end{itemize}

\section{Related Work}
\label{sec:related}

\paragraph{Action-only visuomotor policies.}
Generative behavior cloning methods learn expressive visuomotor policies by modeling multimodal action distributions directly from visual observations. Approaches such as ACT \citep{zhao2023act}, Diffusion Policy \citep{chi2023diffusionpolicy}, and flow-matching policies such as $\pi_0$ \citep{black2024pi0} generate multi-step action chunks conditioned on recent observation history, achieving strong performance on demonstration-driven tasks. Vision-language-action (VLA) models \citep{kim2024openvla,black2024pi0} extend this paradigm by incorporating pretrained vision-language backbones. Despite their effectiveness at imitation, these methods predict only actions: they map observation history directly to actions without explicitly modeling future states.

\paragraph{World-action models with frozen encoders.}
World-Action Models (WAMs) extend reactive policies by explicitly predicting future observations alongside actions. However, most existing approaches rely on frozen visual encoders whose representations are learned independently of downstream prediction and control. Video-diffusion WAMs, including UWM \citep{zhu2025uwm}, Cosmos Policy \citep{kim2026cosmospolicy}, DreamZero \citep{ye2026dreamzero}, and Fast-WAM \citep{yuan2026fastwam}, predict future frames in the latent space of a frozen VAE \citep{kingma2014vae}. Since these encoders are optimized for pixel reconstruction, their representations retain visual details such as textures and lighting that are often irrelevant to control, potentially diverting model capacity from task-relevant dynamics.

More recent approaches replace reconstruction-based latents with features from frozen self-supervised encoders. DexWorldModel \citep{deng2026dexworldmodel} predicts future feature maps and actions using a frozen DINOv3 \citep{simeoni2025dinov3} encoder, while JEPA-WAM \citep{lin2026jepawam} models future latent transitions using a frozen V-JEPA~2.1 \citep{murlabadia2026vjepa21} encoder. Although these approaches avoid pixel reconstruction, their representations remain shaped by pretraining objectives rather than downstream control requirements. Freezing the encoder therefore constrains the latent space available to the world model, limiting its ability to adapt representations to task-relevant dynamics. Furthermore, these models make little use of the predicted future when they act: Fast-WAM \citep{yuan2026fastwam} reports limited benefits from future generation at inference time, while FLARE \citep{zheng2025flare} and JEPA-WAM \citep{lin2026jepawam} use future prediction only as an auxiliary training objective rather than as an active component of policy execution.

\paragraph{End-to-end JEPAs and action-conditioned world models.}
Joint-Embedding Predictive Architectures (JEPAs) \citep{lecun2022path} overcome the limitations of frozen encoders and pixel reconstruction by predicting future states directly in a jointly learned latent space. Because the encoder and predictor are trained together end-to-end, the latent representation can adapt to capture task-relevant dynamics while discarding irrelevant visual variation. Building on this framework, LeWorldModel \citep{maes2026lewm} and LeWAM \citep{fu2026lewam} train a visual encoder and a deterministic latent world model end-to-end from pixels, with LeWAM jointly learning a flow-matching policy within a shared Mixture-of-Transformers. However, both methods formulate the world model as an action-conditioned predictor that requires candidate actions as input to predict future states. While this supports model-based planning through test-time rollout simulation, it prevents the world model from generating future predictions independently to guide direct policy execution and precludes learning dynamics from action-free video. Concurrent work also learns the latent space of a world-action model end-to-end: E2EWAM \citep{zhao2026e2ewam} studies this design space at scale, with action-conditioned future prediction on targets from a momentum encoder, and JAM \citep{meng2026jam} trains a single deterministic predictor that serves as both an action-conditioned world model and a policy. For model-based reinforcement learning, JEDI \citep{lim2026jedi} learns its latent space from an action-conditioned diffusion denoising loss, with a stop-gradient on the future target.

\paragraph{Preventing representation collapse and our positioning.}
Learning latent representations jointly with a predictor introduces the risk of representation collapse, in which the encoder maps observations to constant or low-rank features. Existing self-supervised learning methods address this through stop-gradient operations and momentum teachers \citep{grill2020byol,assran2023ijepa,bardes2024vjepa}, or explicit distributional regularization, including VICReg \citep{bardes2022vicreg} and the isotropic Gaussian regularizer SIGReg \citep{balestriero2025lejepa}, which LeWorldModel and LeWAM adopt. Motion-difference objectives \citep{karmann2026motionjepa} further encourage the preservation of temporally varying information in action-free video. However, these approaches were primarily developed for deterministic feature prediction with squared-error objectives. As we show, end-to-end training with an action-unconditioned flow-matching predictor on live encoder targets introduces additional collapse mechanisms that conventional regularization does not adequately address. Simply detaching target representations avoids collapse but compromises the learning of control-relevant features and degrades closed-loop performance (Appendix~\ref{app:collapse}).

Our approach combines the complementary strengths of these paradigms: unlike reactive policies and WAMs that discard future generation at inference, our policy actively uses predicted futures for action generation; unlike frozen-encoder WAMs, our representations are learned end-to-end for future prediction and control; and unlike action-conditioned JEPAs, our world model predicts future states from visual history alone, which can further allow learning from action-free video.

\section{Methodology}
\label{sec:method}

\subsection{Problem Formulation}
\label{sec:formulation}

At each environment step $t$, the robot receives an image observation $o_t$ and executes a continuous action $a_t \in \mathbb{R}^{d_a}$. (When $V$ cameras are used, each camera provides one image per step; we write a single camera below to keep notation simple.) A learnable visual encoder $f_\theta$ maps any image $o$ to a $d$-dimensional latent vector,
\begin{equation}
	z = f_\theta(o) \in \mathbb{R}^d.
\end{equation}
Around step $t$, we form three sequences using task-specific horizon and stride parameters:
\begin{itemize}
	\item \textbf{History latents} $h = (z_{t-(L-1)\delta_h}, \dots, z_t) \in \mathbb{R}^{L \times d}$, encoding $L$ recent frames spaced $\delta_h$ steps apart;
	\item \textbf{Future latents} $s = (z_{t+\delta}, z_{t+2\delta}, \dots, z_{t+K\delta}) \in \mathbb{R}^{K \times d}$, encoding $K$ upcoming frames spaced $\delta$ steps apart;
	\item \textbf{Action chunk} $a = (a_t, a_{t+1}, \dots, a_{t+H-1}) \in \mathbb{R}^{H \times d_a}$, containing the next $H$ normalized actions ($H \ge K\delta$).
\end{itemize}
The values of $L$, $\delta_h$, $K$, $\delta$ and $H$, and of all other quantities introduced in this section, are listed for each benchmark in Table~\ref{tab:symbols} (Appendix~\ref{app:symbols}).

Our goal is to train the encoder $f_\theta$ end-to-end alongside a single generative model that solves two coupled tasks: (i) predicting future latents from history alone, $p(s \mid h)$, without seeing any actions, and (ii) generating the action chunk from both the history and those predicted futures, $p(a \mid h, s)$.

\subsection{JASPER Architecture}
\label{sec:architecture}

\paragraph{Visual Encoder.}
Every history and future image is encoded independently by the same encoder $f_\theta$, consisting of a convolutional backbone with spatial-softmax keypoints followed by a small MLP that outputs $z \in \mathbb{R}^d$. The encoder is trained from scratch end-to-end, with no pixel decoder and no frozen backbone. During training, each frame receives an independent random crop, so predicting future latents encourages $f_\theta$ to ignore small shifts in camera framing.

\paragraph{Generative Setup via Flow Matching.}
Without action inputs, multiple future outcomes can follow the same visual history, and human demonstrations can likewise contain multimodal actions. JASPER therefore generates both future latents $s$ and actions $a$ via rectified flow matching \citep{lipman2023flowmatching}. During training, we sample a shared flow time $\tau \sim \mathcal{U}[0, 1]$ and standard normal noises $\epsilon_s \sim \mathcal{N}(0, I)$ and $\epsilon_a \sim \mathcal{N}(0, I)$, mixing noise with the targets to form noisy inputs $s_\tau$ and $a_\tau$ (pure noise at $\tau = 0$, clean targets at $\tau = 1$). Given $(h, s_\tau, a_\tau, \tau)$, the network predicts the velocities $(\hat{v}_s, \hat{v}_a)$ that point from the noise toward the clean targets $(s - \epsilon_s, a - \epsilon_a)$.

\paragraph{Three-Stream Transformer and One-Way Mask.}
We project $h$, $s_\tau$, and $a_\tau$ to width $d_m$, add positional and token-type embeddings, and concatenate them into a single sequence $[h \;\|\; s_\tau \;\|\; a_\tau]$ passed through a Mixture-of-Transformers (MoT). Although all tokens sit in one sequence and share self-attention, each of the three token types has \textbf{its own set of weights}---separate query-key-value projections, output layers, and MLPs for history, future latents, and actions---with $\tau$ injected into the future and action streams via AdaLN-Zero \citep{peebles2023dit}. Giving each modality its own weights prevents gradient interference between encoding the past, predicting the future, and generating actions.

Information flow across tokens is controlled by a simple \textbf{one-way attention mask}:
\begin{enumerate}
	\item \textbf{History tokens} attend only to history tokens;
	\item \textbf{Future tokens} attend causally to history tokens and earlier or current future tokens ($1, \dots, k$), and \textbf{never attend to actions};
	\item \textbf{Action tokens} attend to history tokens, \textbf{all $K$ future tokens}, and causally to earlier or current action tokens ($1, \dots, h$).
\end{enumerate}
Linear output heads map the final future and action tokens to $\hat{v}_s$ and $\hat{v}_a$. Because future tokens never see actions, the future stream is a pure visual world model; because action tokens read all future tokens, action generation is guided at every denoising step by the model's evolving prediction of what will happen next.

\paragraph{Preventing Collapse in End-to-End Flow Matching.}
\phantomsection\label{sec:collapse}%
In standard flow matching, the noisy future input is $(1-\tau)\epsilon_s + \tau s$ and the network minimizes $\|\hat{v}_s - (s - \epsilon_s)\|_2^2$. Because $s$ is produced by the live encoder $f_\theta$, gradients from this loss flow back into $f_\theta$ to make future latents predictable. In practice, training this naive objective end-to-end collapses $f_\theta$ onto only a few latent directions, even with anti-collapse regularization. Conversely, detaching $s$ completely ($\mathrm{sg}(s)$) prevents collapse, but ruins closed-loop control because the encoder loses the future-prediction signal that suppresses visual noise (Appendix~\ref{app:collapse}).

In Appendix~\ref{app:collapse}, we derive why this collapse happens. Consider any latent direction whose unpredictable residual has spread $\sigma$:
\begin{itemize}
	\item With plain MSE regression, the minimum achievable loss along that direction is $\sigma^2$. As $\sigma$ gets small, its derivative $2\sigma$ goes to zero, so the pressure to shrink that direction fades away and balances cleanly against a weak regularizer.
	\item With velocity flow matching averaged over $\tau \in [0, 1]$, the minimum achievable loss is instead $\frac{\pi}{2}\sigma$---exact and \textbf{linear} in $\sigma$. Because the derivative stays constant no matter how small $\sigma$ becomes, the reward for shrinking never fades and drives unpredictable directions to zero. This linear pull comes from near-clean steps ($\tau \approx 1$), where $\epsilon_s$ vanishes from the input while remaining part of the target $s - \epsilon_s$.
\end{itemize}
A second source of collapse comes from gradients passing into $f_\theta$ through the \emph{noisy input} $(1-\tau)\epsilon_s + \tau s$, which lets the encoder reduce loss simply by nudging $s$ toward directions the denoiser already predicts well.

JASPER fixes both problems with two small training changes that leave inference untouched:
\begin{enumerate}
	\item \textbf{Clean-latent loss reweighting:} We multiply each sample's future velocity error by $w(\tau) = 3(1-\tau)^2$ (which has mean $1$ over $\tau \sim \mathcal{U}[0,1]$). Algebraically, $(1-\tau)(\hat{v}_s - (s - \epsilon_s))$ is the error on the implied clean future $s_\tau + (1-\tau)\hat{v}_s$; down-weighting $\tau \approx 1$ removes the linear pull and restores a quadratic $\mathcal{O}(\sigma^2)$ loss floor (see Appendix~\ref{app:collapse}).
	\item \textbf{Noised-input stop-gradient:} We detach $s$ where it enters the noisy input while keeping $s$ live in the velocity target:
	\begin{equation}
		s_\tau = (1-\tau)\,\epsilon_s + \tau\,\mathrm{sg}(s), \qquad v_s = s - \epsilon_s.
		\label{eq:input_detach}
	\end{equation}
	This blocks the input shortcut while keeping the target-side learning signal into $f_\theta$.
\end{enumerate}

\subsection{Training Objective}
\label{sec:objective}

\paragraph{Flow-Matching Losses.}
With $s_\tau$ from Eq.~\eqref{eq:input_detach} and $a_\tau = (1-\tau)\epsilon_a + \tau a$, one forward pass of the MoT gives $(\hat{v}_s, \hat{v}_a)$. The future branch regresses $v_s = s - \epsilon_s$ with clean-latent reweighting, and the action branch regresses $v_a = a - \epsilon_a$:
\begin{equation}
	\mathcal{L}_{\mathrm{fut}} = \mathbb{E}_{\tau, \epsilon_s}\!\left[\, 3(1-\tau)^2 \,\|\hat{v}_s - (s - \epsilon_s)\|_2^2 \,\right],
	\qquad
	\mathcal{L}_{\mathrm{act}} = \mathbb{E}_{\tau, \epsilon_s, \epsilon_a}\!\left[\, \|\hat{v}_a - (a - \epsilon_a)\|_2^2 \,\right].
	\label{eq:flow_losses}
\end{equation}

\paragraph{Anti-Collapse and Motion Regularization.}
To keep the encoder from mapping all frames to a single constant point, we apply SIGReg \citep{balestriero2025lejepa}, denoted $\mathcal{L}_{\mathrm{reg}}$, which pushes random 1D projections of the history and future latents toward a standard normal distribution. Furthermore, without action labels, fast-moving objects are harder to predict than static background, which can tempt $f_\theta$ to drop object motion. Following \citet{karmann2026motionjepa}, we add a training-only motion-difference loss (DISReg): a separate encoder $g_\psi$ maps the pixel difference between two frames to $d = g_\psi(o_{t_2} - o_{t_1})$ (across consecutive history frames and future steps), and a small MLP $h_\psi(z_{t_1}, z_{t_2})$ must predict $d$ from the main latents,
\begin{equation}
	\mathcal{L}_{\mathrm{diff}} = \mathbb{E}_{(t_1, t_2)}\!\left[\, \lambda_{\mathrm{pred}}\,\|h_\psi(z_{t_1}, z_{t_2}) - d\|_2^2 + \lambda_d\,\mathcal{L}_{\mathrm{SIGReg}}(d) \,\right],
	\label{eq:disreg}
\end{equation}
where $\mathcal{L}_{\mathrm{SIGReg}}(d)$ prevents $g_\psi$ itself from collapsing. Both $g_\psi$ and $h_\psi$ are discarded after training.

\paragraph{Total Loss.}
All components are trained end-to-end with the combined objective
\begin{equation}
	\mathcal{L} = \lambda_{\mathrm{act}}\,\mathcal{L}_{\mathrm{act}} + \lambda_{\mathrm{fut}}\,\mathcal{L}_{\mathrm{fut}} + \lambda_{\mathrm{reg}}\,\mathcal{L}_{\mathrm{reg}} + \mathcal{L}_{\mathrm{diff}}.
	\label{eq:total_loss}
\end{equation}
The values of the loss weights, and how they were chosen, are given in Appendix~\ref{app:symbols}.

\subsection{Inference}
\label{sec:inference}

At test time, JASPER executes in closed loop without pixel decoding, auxiliary regularizer modules, or rollout search. Given the $L$ most recent frames, we encode the history latents $h$ once, initialize both the future-latent tokens and the action chunk from standard Gaussian noise, and jointly denoise them over $N$ uniform Euler steps at a shared flow time $\tau \in [0, 1]$. At each denoising step, a single forward pass of the MoT updates both modalities in parallel: under the one-way mask, the future tokens refine causally from $h$ alone without seeing actions, while the action tokens attend to both $h$ and these evolving future predictions to update the action chunk. From the resulting denoised chunk $\hat{a}$, the robot executes the first $H_{\mathrm{exec}} \le H$ actions in the environment before re-encoding new observations and replanning ($N$ and $H_{\mathrm{exec}}$ are given in Table~\ref{tab:symbols}).

\section{Experiments}
\label{sec:experiments}

Our experiments answer three questions: (i) does the policy benefit from attending to an imagined future at test time, beyond using future prediction as a training objective? (ii) does learning the representation end-to-end matter, compared with a frozen reconstruction latent? and (iii) does an action-unconditioned future predictor serve control better than an action-conditioned one, and how does the model compare with reactive policies?

\subsection{Experimental Setup}
\label{sec:setup}

\paragraph{Tasks.}
We evaluate on 40 tasks from four simulated benchmarks. Thirty-eight of them require the policy to anticipate how the scene will evolve. \emph{DOMINO} \citep{fang2026domino} contributes 35 dynamic bimanual tasks in which the target objects move while the robot acts; one multi-task policy is trained on all of them. \emph{Peg insertion} from IMBench \citep{maurya2026imbench} applies a perturbation during execution, after which the policy must recover and complete the insertion; we train on 100 demonstrations. \emph{PushT} \citep{chi2023diffusionpolicy} is contact-rich planar pushing, and \emph{ToolHang} \citep{mandlekar2021robomimic} is a high-precision assembly task. The remaining two, \emph{Square} from robomimic with proficient-human (PH) and mixed-quality multi-human (MH) demonstrations, are quasi-static pick-and-insert tasks on which reactive policies are already strong; they test whether imagining the future comes at a cost when little anticipation is needed.

\paragraph{Methods.}
We compare \method{} with LeWAM \citep{fu2026lewam}, the end-to-end world-action model with an action-conditioned predictor whose encoder we share, and with Diffusion Policy \citep{chi2023diffusionpolicy} as a reactive policy, both at a size comparable to ours, DP (small), and at its original size, DP (full). \emph{Masked future} is \method{} trained with the same future-prediction loss, but with action tokens that attend to the history only: future prediction still shapes the representation, yet the policy never reads an imagined future. \emph{Two-stage VAE} trains a VAE on the same encoder, freezes it, and trains the same three-stream predictor on its latent, replacing the end-to-end representation with a reconstruction latent.

\paragraph{Protocol.}
Each method is trained with three seeds per task and evaluated in closed loop at its final checkpoint; DOMINO is evaluated with the benchmark's protocol of 100 episodes for each of its 35 tasks, after correcting a timing mismatch in its evaluation for every method (Appendix~\ref{app:exp_details}). On ToolHang, Square and PushT \method{} has 19.5M parameters, against 21M and 263M for the two Diffusion Policies. Appendix~\ref{app:exp_details} gives the datasets, model sizes and evaluation details of every benchmark.

\subsection{Results}
\label{sec:results}

\begin{table}[t]
	\caption{\textbf{Task success (\%) on 40 tasks.} Mean $\pm$ sample standard deviation over three training seeds; bold marks the highest and underline the second-highest mean per row. For DOMINO we list the average over its 35 tasks and seven of the 18 tasks on which \method{} leads all other methods (all 35: Table~\ref{tab:domino_tasks}).}
	\label{tab:results}
	\centering
	\small
	\setlength{\tabcolsep}{2pt}
\begin{tabular}{lcccccc}
	\toprule
	& & \multicolumn{2}{c}{Variants of \method{}} & \multicolumn{3}{c}{Baselines} \\
	\cmidrule(lr){3-4} \cmidrule(lr){5-7}
	Task & \method{} (ours) & Masked future & Two-stage VAE & LeWAM & DP (small) & DP (full) \\
	\midrule
	\multicolumn{7}{l}{\emph{DOMINO, seven of its 35 tasks}} \\
	\quad click alarmclock & \textbf{30.0} \sd{1.0} & \underline{24.0} \sd{2.6} & 21.3 \sd{3.2} & 19.3 \sd{0.6} & 21.3 \sd{2.1} & 21.7 \sd{2.5} \\
	\quad put bottles dustbin & \textbf{51.3} \sd{2.5} & \underline{45.7} \sd{2.1} & 44.3 \sd{2.5} & 33.3 \sd{4.0} & 39.0 \sd{5.6} & 39.0 \sd{1.7} \\
	\quad place bread skillet & \textbf{26.0} \sd{5.6} & 19.7 \sd{5.0} & \underline{23.7} \sd{6.8} & 21.0 \sd{1.0} & 17.3 \sd{3.2} & 19.3 \sd{3.8} \\
	\quad place can basket & \textbf{23.0} \sd{2.6} & 16.7 \sd{1.5} & \underline{18.3} \sd{4.0} & 15.3 \sd{2.3} & 4.3 \sd{5.9} & 4.3 \sd{5.1} \\
	\quad dump bin bigbin & \textbf{43.7} \sd{0.6} & \underline{38.7} \sd{2.1} & 33.7 \sd{0.6} & 36.7 \sd{5.5} & 34.3 \sd{2.5} & 29.0 \sd{9.5} \\
	\quad place container plate & \textbf{72.0} \sd{2.6} & \underline{70.7} \sd{2.5} & \underline{70.7} \sd{2.5} & 69.0 \sd{2.6} & 30.0 \sd{4.4} & 29.7 \sd{4.7} \\
	\quad move playingcard away & \textbf{17.7} \sd{1.5} & \underline{14.7} \sd{3.2} & 11.7 \sd{2.1} & 11.7 \sd{6.4} & 1.0 \sd{1.0} & 1.0 \sd{1.0} \\
	\addlinespace[3pt]
	DOMINO, all 35 tasks & \textbf{31.1} \sd{0.5} & \underline{30.9} \sd{0.6} & 27.6 \sd{0.0} & 24.3 \sd{0.7} & 13.7 \sd{0.7} & 12.7 \sd{1.2} \\
	\midrule
	Peg insertion & \underline{56.0} \sd{5.3} & 42.0 \sd{5.3} & 34.0 \sd{2.0} & \textbf{58.0} \sd{2.0} & 44.0 \sd{5.3} & 52.0 \sd{8.7} \\
	PushT & 50.5 \sd{8.0} & 35.7 \sd{12.3} & 23.3 \sd{3.5} & 37.7 \sd{5.8} & \underline{56.5} \sd{7.5} & \textbf{58.3} \sd{6.2} \\
	ToolHang & 80.0 \sd{8.1} & 76.5 \sd{3.3} & 49.6 \sd{2.0} & 76.2 \sd{5.1} & \textbf{89.5} \sd{3.7} & \underline{83.6} \sd{1.4} \\
	Square (PH) & \underline{91.8} \sd{1.6} & \textbf{92.2} \sd{2.5} & 74.4 \sd{2.5} & 91.1 \sd{0.3} & 80.4 \sd{3.4} & 85.1 \sd{5.0} \\
	Square (MH) & \underline{74.7} \sd{6.1} & \textbf{75.6} \sd{2.8} & 59.6 \sd{4.8} & 70.9 \sd{5.0} & 68.9 \sd{3.9} & 73.1 \sd{1.4} \\
	\midrule
	Average of 40 tasks & \textbf{36.1} & \underline{35.1} & 30.2 & 29.6 & 20.5 & 19.9 \\
	\bottomrule
\end{tabular}
\end{table}

\begin{figure}[t]
	\centering
\begin{tikzpicture}
\begin{axis}[
	ybar, bar width=4.4pt, bar shift=0pt, width=\linewidth, height=3.5cm,
	xmin=0, xmax=41, xtick=\empty, ymin=-12, ymax=23, ytick={-10,0,10,20},
	ylabel={Points of success}, xlabel={40 tasks, sorted by margin},
	ymajorgrids, grid style={black!10}, axis x line*=bottom, axis y line*=left, axis line style={black!55}, tick style={black!55},
	y tick label style={font=\footnotesize\sffamily}, label style={font=\small\sffamily},
	extra y ticks={0}, extra y tick labels={}, extra y tick style={grid style={black!55}}, clip=false,
]
\addplot[fill=jas, draw=none] coordinates {(1,17.7) (2,17.0) (3,16.3) (4,12.3) (5,12.3) (6,12.0) (7,9.7) (8,9.7) (9,9.7) (10,9.0) (11,8.7) (12,8.3) (13,8.3) (14,7.7) (15,7.0) (16,6.3) (17,6.3) (18,6.0) (19,5.7) (20,5.0) (21,4.7) (22,4.3) (23,4.0) (24,4.0) (25,3.7) (26,3.0) (27,2.7) (28,2.3) (29,2.3) (30,2.0) (31,1.7) (32,1.5) (33,0.7) (34,0.7)};
\addplot[fill=g3, draw=none] coordinates {(35,-1.0) (36,-2.0) (37,-2.0) (38,-3.7) (39,-7.8) (40,-9.5)};
\node[font=\tiny\sffamily, text=black!65, rotate=90, anchor=west] at (axis cs:35,0.4) {place bread basket};
\node[font=\tiny\sffamily, text=black!65, rotate=90, anchor=west] at (axis cs:36,0.4) {place shoe};
\node[font=\tiny\sffamily, text=black!65, rotate=90, anchor=west] at (axis cs:37,0.4) {Peg insertion};
\node[font=\tiny\sffamily, text=black!65, rotate=90, anchor=west] at (axis cs:38,0.4) {adjust bottle};
\node[font=\tiny\sffamily, text=black!65, rotate=90, anchor=west] at (axis cs:39,0.4) {PushT};
\node[font=\tiny\sffamily, text=black!65, rotate=90, anchor=west] at (axis cs:40,0.4) {ToolHang};
\node[font=\footnotesize\sffamily\bfseries, text=jas, anchor=west] at (axis cs:12,18) {\method{} ahead on 34 of 40 tasks};
\end{axis}
\end{tikzpicture}
	\caption{\textbf{Margin of \method{} over the best baseline on each of the 40 tasks:} success of \method{} minus the highest among LeWAM and the two Diffusion Policies. The six tasks on which it is not ahead are named.}
	\label{fig:margin}
\end{figure}
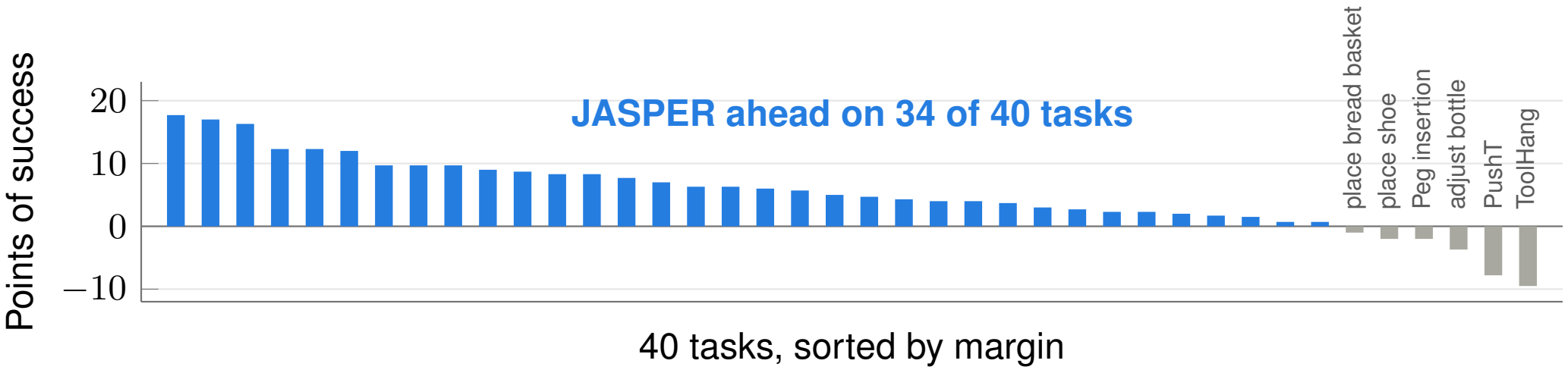

Table~\ref{tab:results} reports the results, and Figure~\ref{fig:margin} shows the margin of \method{} over the baselines on each of the 40 tasks; Appendix~\ref{app:more_results} plots the comparisons of Table~\ref{tab:results}.

\paragraph{Imagined futures improve action generation.}
\method{} and the masked-future variant share the architecture, the future-prediction loss and the training recipe; they differ only in whether the action tokens may attend to the future tokens. Removing this access lowers success from 50.5\% to 35.7\% on PushT, from 56.0\% to 42.0\% on peg insertion, and from 80.0\% to 76.5\% on ToolHang. On DOMINO the effect depends on the task: reading the imagined future adds 5 to 6 points on tasks such as \emph{click alarmclock} (from 24.0\% to 30.0\%), \emph{place can basket} (from 16.7\% to 23.0\%) and \emph{place bread skillet} (from 19.7\% to 26.0\%). The benefit of future prediction is therefore not limited to shaping the representation during training: the policy acts better when it reads the imagined future while generating actions. On the two Square tasks, the two models are within one point of each other (91.8\% against 92.2\%, and 74.7\% against 75.6\%). Where the current observation already determines the action, attending to the future is not needed, and it does not hurt.

\paragraph{End-to-end representations matter.}
Training the same predictor on a frozen VAE latent lowers the average over the 40 tasks from 36.1\% to 30.2\%: by 3.5 points on DOMINO and by 15.1 to 30.4 points on the other five tasks, although the two models share the encoder architecture, the predictor and the flow-matching objective. A latent learned jointly with future prediction and control is thus a substantially better space in which to imagine than one learned for pixel reconstruction.

\paragraph{Action-unconditioned imagination outperforms action-conditioned prediction.}
Replacing the action-conditioned predictor of LeWAM with an action-unconditioned future predictor that the policy reads during denoising raises success on 36 of the 40 tasks: on 32 of the 35 DOMINO tasks, where the average rises from 24.3\% to 31.1\%, and by 12.8 points on PushT, 3.8 on ToolHang and on Square (MH), and 0.7 on Square (PH). On peg insertion the two models are within two points (56.0\% against 58.0\%). The gains are largest on PushT and DOMINO, where objects keep moving and the right action depends most strongly on how the scene will evolve.

\paragraph{Comparison with reactive policies.}
On DOMINO, \method{} is ahead of both Diffusion Policies on every one of the 35 tasks and reaches 31.1\% on average, against 12.7\% and 13.7\% for the full-size and the small Diffusion Policy, more than doubling their success on dynamic manipulation. It is also ahead of the full-size and the small Diffusion Policy on peg insertion (by 4.0 and 12.0 points) and on both Square tasks (by 6.7 and 11.4 points on PH, and by 1.6 and 5.8 points on MH). Diffusion Policy leads on PushT and ToolHang; on both of these tasks, access to the imagined future is what brings \method{} from the level of its masked variant toward that of the reactive baselines. Taken together, \method{} is ahead of LeWAM and of both Diffusion Policies on 34 of the 40 tasks (Figure~\ref{fig:margin}).

\subsection{Ablations and Further Results}
\label{sec:ablations}

\begin{table}[t]
	\caption{\textbf{Ablations: \method{} minus one component.} Success (\%) and difference of rounded means; \ns{gray}: inside the seed spread of the full model.}
	\label{tab:ablations}
	\centering
	\begin{tabular}{lcccc}
		\toprule
		& \multicolumn{2}{c}{ToolHang (3 seeds)} & \multicolumn{2}{c}{PushT (3 seeds)} \\
		\cmidrule(lr){2-3} \cmidrule(lr){4-5}
		Variant & Success & $\Delta$ & Success & $\Delta$ \\
		\midrule
		\method{} (full)                         & 80.0 & --      & 50.5 & -- \\
		\midrule
		no clean-latent loss reweighting         & 73.1 & \ns{$-6.9$}  & 40.5 & $-10.0$ \\
		no noised-input stop-gradient            & 84.7 & \ns{$+4.7$}  & 38.7 & $-11.8$ \\
		no future stream (two streams, 16.8M)    & 70.4 & $-9.6$  & 45.5 & \ns{$-5.0$} \\
		no one-way mask (future attends actions) & 81.1 & \ns{$+1.1$}  & 24.3 & $-26.2$ \\
		no future prediction (reactive policy)     & 67.1 & $-12.9$ & 36.7 & $-13.8$ \\
		no motion-difference loss                & 79.6 & \ns{$-0.4$}  & 48.0 & \ns{$-2.5$} \\
		\bottomrule
	\end{tabular}
\end{table}

\paragraph{The two loss changes prevent the collapse and add success.}
With the naive future loss the latent keeps 4.0 effective dimensions of 192 and its linear probe of the simulator state falls to 0.76; with either change alone the rank returns to 8.8 or 11.7, and with both it reaches 13.7, with a state probe of 0.92, level with LeWAM (Table~\ref{tab:collapse}). Both changes also pay off in control: on PushT the reweighting adds 10.0 points and the stop-gradient 11.8, and on ToolHang the reweighting adds 6.9.

\paragraph{Every architectural choice contributes.}
The one-way mask, which is what makes the future predictor action-unconditioned, adds 26.2 points on PushT, the largest effect we measure, and the separate future stream adds 9.6 points on ToolHang and 5.0 on PushT. On ToolHang the model is robust to removing the mask, the stop-gradient or the motion-difference loss (Appendix~\ref{app:ablations}).

\paragraph{Future prediction and its use at test time.}
The \emph{reactive policy} is \method{} with the future loss switched off and the future hidden from the action tokens. On ToolHang, success rises from 67.1\% for the reactive policy to 76.5\% when future prediction is used as a training objective only, and to 80.0\% when the policy also reads the imagined future; on PushT the corresponding numbers are 36.7\%, 35.7\% and 50.5\%. The policy indeed acts on what it imagines (Appendix~\ref{app:use}): if the future tokens of a ToolHang model are left as noise at inference, its closed-loop success falls from 80.7\% to 1.3\%, and the future of another episode raises its action error more than removing the future altogether.

\paragraph{Comparison with vision-language-action models.}
On DOMINO, \method{} reaches 31.1\% with 125M parameters and no pretraining, against 32.1\% for PUMA \citep{fang2026domino} and 29.9\% for fine-tuned $\pi_{0.5}$ \citep{black2025pi05}, two vision-language-action models with 25 to 35 times more parameters (Appendix~\ref{sec:vla}).

\paragraph{Learning from unlabelled video.}
Because the future predictor takes no action input, \method{} can train its future loss on episodes without action labels. With 50 labelled ToolHang demonstrations, adding the remaining episodes as unlabelled video raises success from 20.0\% to 48.9\%, above every labelled-only model (at most 36.2\%), and with 25 labels on Square (PH) from 36.4\% to 47.5\% (Appendix~\ref{sec:lowdata}).

\section{Conclusion}
\label{sec:conclusion}

We presented \method{}, an end-to-end latent world-action model that jointly learns its encoder, an action-unconditioned flow-matching future predictor, and a policy within a three-stream Mixture-of-Transformers, in which the policy attends to the imagined future at every denoising step. We identified two mechanisms by which flow matching on live encoder targets collapses the representation, and addressed them with clean-latent loss reweighting and a noised-input stop-gradient, enabling stable end-to-end training. Across 40 manipulation tasks, hiding the imagined future from the policy lowers success by up to 15 points, \method{} improves over an action-conditioned world-action model on 36 tasks and more than doubles the success of Diffusion Policy on dynamic manipulation, and a frozen reconstruction latent falls well behind the jointly learned one. Because its future predictor requires only visual history, \method{} also learns from action-free video: with 50 labelled demonstrations on ToolHang, unlabelled video of the task more than doubles its success. Scaling this to large collections of unlabelled video and evaluating on physical robots are our next steps.

\section*{Acknowledgments}
We thank \href{https://krrish94.github.io/}{Dr.~Krishna Murthy Jatavallabhula} (Johns Hopkins University) for his guidance on the project and his overall feedback, and \href{https://haiyuwu.github.io/}{Haiyu Wu} (Altos Labs) and \href{https://minghaofu.com/}{Minghao Fu} (UC San Diego) for their valuable feedback on our experimental design.

\bibliographystyle{unsrtnat}
\bibliography{references}

\appendix

\section{Model Details}
\label{app:method_details}

Section~\ref{sec:method} describes \method{} in general terms. This appendix follows the same order and notation and adds what the main text leaves open: the concrete architecture, the values of all quantities, and the evidence behind the two changes of Section~\ref{sec:collapse}.

\subsection{Values of the quantities of Section~\ref{sec:method}}
\label{app:symbols}

\begin{table}[!htb]
	\caption{\textbf{Symbols of Section~\ref{sec:method} and their values.} The middle column covers ToolHang, Square, PushT and peg insertion.}
	\label{tab:symbols}
	\centering
	\small
	\begin{tabular}{llcc}
		\toprule
		Symbol & Meaning & Single-task benchmarks & DOMINO \\
		\midrule
		$V$ & cameras & 1 (peg insertion: 3) & 3 \\
		$L$ & history frames & 2 & 4 \\
		$\delta_h$ & steps between history frames & 1 & 10 \\
		$K$ & future latents & 2 & 3 \\
		$\delta$ & steps between future latents & 5 & 10 \\
		$H$ & actions in a chunk & 10 & 30 \\
		$H_{\mathrm{exec}}$ & actions executed per chunk & 5 & 8 \\
		$N$ & Euler steps at inference & 8 & 8 \\
		$d$ & latent dimension & 192 & 192 \\
		$d_m$ & transformer width (depth, heads) & 192 (4, 4) & 512 (8, 8) \\
		$d_a$ & action dimension & 7 (PushT: 2) & 14 \\
		\midrule
		$\lambda_{\mathrm{act}}$ & weight of the action loss & 1 & 1 \\
		$\lambda_{\mathrm{fut}}$ & weight of the future loss & 1 & 1 \\
		$\lambda_{\mathrm{reg}}$ & weight of SIGReg & 0.013 (PushT: 0.04) & 0.013 \\
		$\lambda_{\mathrm{pred}}$ & motion-difference loss, prediction term & 0.5 & 0.5 \\
		$\lambda_d$ & motion-difference loss, SIGReg term & $= \lambda_{\mathrm{reg}}$ & $= \lambda_{\mathrm{reg}}$ \\
		\bottomrule
	\end{tabular}
\end{table}

\paragraph{How the loss weights were chosen.}
The action and future losses are both mean squared velocity errors on standardized targets, and we keep $\lambda_{\mathrm{act}} = \lambda_{\mathrm{fut}} = 1$ on every task without tuning. The SIGReg weight is the one weight that we selected. On ToolHang we compared $\lambda_{\mathrm{reg}} = 0.013$ and $0.04$ and kept 0.013 (84.7\% against 68.0\% for one training seed); this value is used unchanged on Square, peg insertion and DOMINO. On PushT we kept $0.04$ (50.5\% against 39.3\% at 0.013 over three training seeds), where the larger weight gives a higher effective rank of the latent. For the motion-difference loss we fix $\lambda_{\mathrm{pred}} = 0.5$ and tie its SIGReg weight to that of the main latent, $\lambda_d = \lambda_{\mathrm{reg}}$, so that it adds no further weight to select.

\subsection{Architecture}
\label{app:architecture}

\paragraph{Encoder $f_\theta$.}
The encoder is a ResNet-18 \citep{he2016resnet} with GroupNorm, followed by a $1 \times 1$ convolution to 32 feature maps and a spatial softmax that turns them into 32 image keypoints (64 numbers). An MLP projector with hidden width 384 and BatchNorm maps the keypoints to the latent $z \in \mathbb{R}^{192}$, so each image becomes one token. The trunk is that of Diffusion Policy and the projector that of LeWAM. With several cameras, each camera has its own tokens. The encoder has 11.3M parameters.

\paragraph{Three-stream predictor.}
The Mixture-of-Transformers \citep{liang2025mot} has width 192, depth 4, 4 heads, MLP ratio 4 and dropout 0.1. Each of the three streams owns its query, key, value and output projections, its MLP and its time-conditioning module. The flow time $\tau$ is embedded with sinusoidal features and enters the future and action streams through AdaLN-Zero \citep{peebles2023dit}; history tokens are not modulated. Each output head is a LayerNorm followed by a linear layer. The predictor and its heads have 8.2M parameters, and the whole model has 19.5M at test time. On DOMINO the predictor is wider and deeper (Table~\ref{tab:symbols}), for 125M parameters in total.

\paragraph{One-way mask.}
Table~\ref{tab:mask} writes the mask of Section~\ref{sec:architecture} as a matrix. The action tokens receive noised actions, as in any flow-matching policy; what the mask excludes is that a future token reads them, in any layer. The imagined future is therefore a function of the history and the noise alone. Since both outputs share the flow time $\tau$, the action tokens always see a future that is as noisy as they are, in training and at test time.

\begin{table}[!htb]
	\caption{\textbf{Attention mask} (rows: queries; columns: keys). Future tokens never attend to action tokens. ``Causal'': a token attends to itself and to earlier tokens of its group.}
	\label{tab:mask}
	\centering
	\begin{tabular}{lccc}
		\toprule
		Query $\backslash$ Key & History tokens & Future tokens & Action tokens \\
		\midrule
		History tokens & $\checkmark$ & --            & -- \\
		Future tokens  & $\checkmark$ & causal        & \textbf{blocked} \\
		Action tokens  & $\checkmark$ & $\checkmark$  & causal \\
		\bottomrule
	\end{tabular}
\end{table}

\subsection{Collapse and the two changes}
\label{app:collapse}

This subsection gives the evidence and the derivation behind Section~\ref{sec:collapse}.

\paragraph{How we measure collapse.}
We measure two quantities on the encoder's latents: the \emph{effective rank} \citep{roy2007effective}, a soft count of the dimensions that the latents use, and a \emph{state probe}, a regression from the latent to the simulator state scored by $R^2$ on held-out frames. By collapse we mean that the latent loses directions that are needed to read the state: the rank drops and the linear probe degrades.

\begin{table}[!htb]
	\caption{\textbf{The naive future loss collapses the latent; the two changes restore it.} Effective rank of the latent and probes of the simulator state on ToolHang, from development runs; the two single-change rows come from closely related variants of the model.}
	\label{tab:collapse}
	\centering
	\begin{tabular}{lccc}
		\toprule
		& Effective rank & \multicolumn{2}{c}{State probe ($R^2$)} \\
		\cmidrule(lr){3-4}
		Future loss & (of 192) & linear & MLP \\
		\midrule
		None (reactive policy, action loss only)      & 53   & 0.85 & 0.95 \\
		Naive flow matching (Section~\ref{sec:collapse}) & 4.0  & 0.76 & 0.91 \\
		Naive + noised-input stop-gradient only       & 11.7 & 0.91 & 0.93 \\
		Naive + clean-latent loss reweighting only    & 8.8  & 0.89 & 0.90 \\
		Both changes (\method{}), Eq.~\eqref{eq:flow_losses}             & 13.7 & 0.92 & 0.95 \\
		\midrule
		LeWAM (action-conditioned, regressed future)  & 16.5 & 0.89 & 0.94 \\
		\bottomrule
	\end{tabular}
\end{table}

\paragraph{The naive loss collapses the latent.}
With the naive flow-matching loss on live targets, the latent keeps 4.0 effective dimensions and the linear state probe falls to 0.76, although SIGReg and the action loss are both present (Table~\ref{tab:collapse}). A model trained without any future loss has rank 53, so the collapse comes with the future loss. Either change alone restores the rank to 8.8 or 11.7; both together give 13.7 with a linear probe of 0.92, level with LeWAM.

\paragraph{Why flow matching rewards shrinking.}
We follow one feature (one direction of the future latent $s$) that the history cannot predict, and write $\sigma$ for its scale, which the encoder controls. No predictor can remove the error on this feature, so the smallest loss that can be reached on it, the \emph{loss floor}, depends on $\sigma$ alone, and the gradient of the floor with respect to $\sigma$ is the encoder's incentive to shrink the feature.

\emph{Regression.} A regression loss predicts the feature itself. The best prediction is its mean, and the floor is the variance, $\sigma^2$. The gradient, $2\sigma$, goes to zero with $\sigma$: the smaller the feature, the less there is to gain from shrinking it further, and a regularizer of small weight balances it.

\emph{Flow matching.} At flow time $\tau$ the network sees $s_\tau = (1-\tau)\,\epsilon_s + \tau s$ and must output $s - \epsilon_s$, so it has to tell the noise and the feature apart from their mixture. The input contains the noise at scale $1-\tau$ and the feature at scale about $\sigma$, which gives two regimes. While the noise dominates, $1 - \tau \gg \sigma$, the input reveals the noise and the error is small, about $\sigma^2 / (1-\tau)^2$. Once the noise is smaller than the feature, $1 - \tau \lesssim \sigma$, the feature hides the noise and the error is of order one, whatever the value of $\sigma$. The second regime covers a fraction of about $\sigma$ of all flow times, so the floor is about $\sigma \times 1$: it is \emph{linear} in $\sigma$, and the exact value is $\frac{\pi}{2}\sigma$ (Appendix~\ref{app:toy}). Its gradient is the constant $\frac{\pi}{2}$. Halving a feature always halves its loss, however small the feature already is, so a regularizer of fixed weight cannot hold it, and the unpredictable features are driven to zero. Summed over features, a floor that is linear in each scale acts like a penalty on the rank of the latent.

This also shows where to intervene. The linear term comes from the end of the flow path, $\tau \approx 1$, and in the one-dimensional model it reaches the encoder through the noisy input $s_\tau$, not through the target (Appendix~\ref{app:toy}).

\paragraph{Detaching the target is not a remedy.}
A stop-gradient on the target $s$ removes the incentive to shrink, since the encoder no longer receives any gradient from the future loss through the target. In development runs on ToolHang with a detached target, the latent indeed stays rich, with an effective rank above 40 and a linear state probe of 0.88, but closed-loop success falls to 8.6\% over two training seeds, against 63.5\% for the same model with a live target. The encoder of the detached model is also several times more sensitive to a shift of the image by three pixels (1.7 against 0.45, relative to the change of the latent between consecutive frames): without a live target, nothing pushes the representation to discard nuisance variation that cannot be predicted. \method{} therefore keeps the target live and removes the two causes of the collapse instead.

\paragraph{The two changes.}
Each change removes one of these two ingredients. \emph{Clean-latent loss reweighting}: since $s = s_\tau + (1-\tau)\,v_s$, a predicted velocity implies a prediction of the clean latent, $\hat{s} = s_\tau + (1-\tau)\,\hat{v}_s$, and $(1-\tau)^2\,\|\hat{v}_s - v_s\|^2 = \|\hat{s} - s\|^2$. Weighting the velocity error by $3(1-\tau)^2$ therefore gives the error of the implied clean latent (the factor 3 makes the weight average to one), down-weights $\tau \approx 1$, and makes the loss floor quadratic in $\sigma$. \emph{Noised-input stop-gradient} (Eq.~\eqref{eq:input_detach}): the forward pass is unchanged, and only the gradient from the future loss into the encoder through the token input is removed. The gradient through the target stays, which distinguishes it from the detached targets of momentum-encoder JEPAs. In the one-dimensional model of Appendix~\ref{app:toy} either change makes the pull toward $\sigma \to 0$ vanish; we use both because each adds 10 to 12 points of success on PushT (Table~\ref{tab:ablations}).

\subsection{Regularizers}
\label{app:regularizers}

\paragraph{SIGReg ($\mathcal{L}_{\mathrm{reg}}$).}
For a batch of latents we draw 1024 random unit directions, project the latents onto each, and compare the empirical characteristic function of the projections with that of a standard Gaussian using the Epps--Pulley statistic \citep{epps1983test,balestriero2025lejepa}, integrated with 17 knots on $[0, 3]$. The statistic is computed separately for each frame position (each history frame and each future frame) and averaged.

\paragraph{Motion-difference loss ($\mathcal{L}_{\mathrm{diff}}$).}
The difference encoder $g_\psi$ has the architecture of $f_\theta$ and embeds the signed pixel difference of two normalized frames; $h_\psi$ is a three-layer MLP of hidden width 512. The frame pairs are chained across the window: consecutive history frames, the last history frame with the first future frame, and consecutive future frames. $g_\psi$ and $h_\psi$ have 11.9M parameters and are used in training only.

\FloatBarrier
\section{Training Details}
\label{app:implementation}

\paragraph{Inputs and targets.}
Images are $224 \times 224$ RGB, normalized with the ImageNet mean and standard deviation. In training each frame is randomly cropped to $202 \times 202$; at test time a center crop is used. Actions are standardized per dimension. The arm tasks run at 20\,Hz, so with $\delta = 5$ the two future latents are 0.25\,s and 0.5\,s ahead; PushT runs at 10\,Hz. History frames before the start of an episode are masked from attention, and future frames and actions beyond its end are masked from the losses.

\paragraph{Optimization.}
Table~\ref{tab:hparams} lists the optimization settings. All parts are trained together from scratch. We keep an exponential moving average (EMA) of the weights, with the schedule of Diffusion Policy, and evaluate it. 

\paragraph{Compute.}
One single-task model trains in about 5.5 hours on one NVIDIA H100 (ToolHang, PushT and Square). The DOMINO model of \method{} trains for 30 epochs on four H100 GPUs, with an effective batch size of 256, in about 5.6 hours. One DOMINO evaluation under the full protocol (3,500 episodes with ray-traced rendering) takes 5 to 7 hours when two evaluations share a server with eight NVIDIA RTX PRO 6000 GPUs. The project as a whole, including preliminary experiments that are not reported here, used substantially more compute than the reported runs.

\begin{table}[!htb]
	\caption{\textbf{Optimization settings of \method{}} on the single-task benchmarks.}
	\label{tab:hparams}
	\centering
	\begin{tabular}{ll}
		\toprule
		Setting & Value \\
		\midrule
		Flow time (training) & $\tau \sim \mathcal{U}(0,1)$, shared by future and action tokens \\
		Optimizer & AdamW \citep{loshchilov2019adamw}, default betas \\
		Learning rate / weight decay & $10^{-4}$ / $10^{-4}$ \\
		Gradient clipping & global norm 1.0 \\
		Batch size & 64 \\
		Epochs / warm-up epochs & 120 / 10 (PushT: 480 / 40) \\
		Schedule & linear warm-up, then cosine decay \\
		EMA decay at step $n$ & $\min\!\big(0.9999,\; 1 - (1+n)^{-0.75}\big)$ \\
		Precision & 32-bit floating point \\
		GPUs per run & 1 (NVIDIA H100) \\
		\bottomrule
	\end{tabular}
\end{table}

\FloatBarrier
\section{Experimental Details}
\label{app:exp_details}

\paragraph{Datasets.}
ToolHang and Square (PH) contain 200 proficient-human demonstrations each and Square (MH) contains 300 mixed-quality demonstrations from several operators \citep{mandlekar2021robomimic}; PushT contains 206 demonstrations \citep{chi2023diffusionpolicy}. For these tasks every method observes a single front camera, without wrist camera or robot state, and ten episodes per task are held out for validation (twenty on PushT). For peg insertion \citep{maurya2026imbench} we collect 100 demonstrations with a scripted expert and use the front, top and wrist cameras. DOMINO \citep{fang2026domino} provides 50 demonstrations for each of its 35 bimanual tasks with moving targets; we use the head camera and the two wrist cameras, and actions are 14-dimensional absolute joint positions.

\paragraph{Methods.}
\method{}, the masked-future variant, the two-stage VAE and LeWAM share the encoder architecture and the settings of Table~\ref{tab:symbols}; \method{} and its variants use EMA weights at evaluation. LeWAM is trained and evaluated in its original configuration \citep{fu2026lewam}. The \emph{masked-future} variant removes the attention from action tokens to future tokens and keeps everything else, including the future loss. The \emph{two-stage VAE} first trains a VAE on the same encoder and then trains the predictor on its frozen, standardized latent, without SIGReg or the motion-difference loss. The \emph{reactive policy} of Section~\ref{sec:ablations} sets $\lambda_{\mathrm{fut}} = 0$ and hides the future tokens from the action tokens. Diffusion Policy predicts 16 actions and executes 8. On DOMINO, one multi-task model per method is trained for 30 epochs on all 35 tasks with a learned task embedding, and the two Diffusion Policies have 45M and 294M parameters. LeWAM's predictor is widened on DOMINO (width 688) so that its parameter count (126M) matches that of \method{} (125M).

\paragraph{Assets and licences.}
All benchmarks are public. robomimic \citep{mandlekar2021robomimic}, the PushT environment and demonstrations of Diffusion Policy \citep{chi2023diffusionpolicy} and IMBench \citep{maurya2026imbench} are released under the MIT licence, and DOMINO \citep{fang2026domino}, code and data, under the Apache-2.0 licence. PUMA is evaluated from its released checkpoint, and $\pi_{0.5}$ is fine-tuned from its public release.

\paragraph{Evaluation.}
On ToolHang and Square each trained model is evaluated with three evaluation seeds of 50 rollouts, with start states drawn from the dataset and success given by the simulator's task predicate. On PushT each model is evaluated from 100 fixed random start states with two sampling seeds. On peg insertion each model is evaluated on 50 episodes with unseen seeds.

\paragraph{DOMINO: timing correction.}
We found a timing mismatch in the benchmark's evaluation and corrected it for every method. The evaluation advances the moving object by 0.1\,s of its velocity at every policy step, whereas one frame of the demonstrations spans 0.06\,s. A policy that executes one demonstrated action per step therefore moves $5/3$ times slower, relative to the object, than in the data it was trained on. We resample each predicted action chunk so that one executed action covers $5/3$ demonstration frames, which restores the timing of the demonstrations, and all methods execute 8 actions per query. The same correction is applied to \method{}, its variants, LeWAM, both Diffusion Policies, PUMA and $\pi_{0.5}$; nothing else in the benchmark or in the released PUMA model is changed. With it, the released PUMA checkpoint reaches 32.1\%, against 17.2\% in its publication.

\paragraph{DOMINO: evaluation episodes.}
All DOMINO results (Tables~\ref{tab:results},~\ref{tab:vla} and~\ref{tab:domino_tasks}) use the benchmark's full protocol, 100 episodes for each of the 35 tasks, with the benchmark's fixed evaluation episodes, so that the comparison between methods is paired. PUMA is the released checkpoint, and $\pi_{0.5}$ is fine-tuned on the DOMINO demonstrations for 30k steps.

\paragraph{DOMINO: results per task.}
Table~\ref{tab:domino_tasks} lists all 35 tasks. \method{} is ahead of LeWAM on 32 of them and ahead of both Diffusion Policies on all 35. Against its own masked-future variant it is ahead on 21 tasks and behind on 13, with nearly the same average; it leads all five other methods on 18 tasks, seven of which are listed in Table~\ref{tab:results}.

\begin{table}[!htb]
	\caption{\textbf{DOMINO: success (\%) per task}, 100 episodes per task. Mean over three training seeds. Tasks are ordered by the margin of \method{} over the best of LeWAM and the two Diffusion Policies. Bold: highest value in the row.}
	\label{tab:domino_tasks}
	\centering
	\scriptsize
	\setlength{\tabcolsep}{5pt}
\begin{tabular}{lcccccc}
	\toprule
	Task & \method{} & Masked future & Two-stage VAE & LeWAM & DP (small) & DP (full) \\
	\midrule
	place empty cup & 41.3 & \textbf{49.0} & 34.0 & 23.7 & 3.0 & 2.3 \\
	shake bottle horizontally & \textbf{63.0} & \textbf{63.0} & 52.0 & 46.0 & 45.0 & 39.7 \\
	shake bottle & \textbf{56.7} & 53.3 & 42.7 & 39.3 & 40.3 & 37.7 \\
	put bottles dustbin & \textbf{51.3} & 45.7 & 44.3 & 33.3 & 39.0 & 39.0 \\
	stamp seal & \textbf{40.0} & 38.3 & 34.0 & 27.7 & 9.7 & 2.3 \\
	place fan & 19.3 & \textbf{20.0} & 16.0 & 7.3 & 1.3 & 0.3 \\
	hanging mug & 23.7 & \textbf{29.7} & 19.3 & 14.0 & 5.0 & 5.3 \\
	place phone stand & 26.7 & \textbf{31.0} & 27.3 & 17.0 & 5.3 & 4.0 \\
	place object basket & \textbf{38.7} & 35.3 & 32.7 & 29.0 & 5.7 & 2.7 \\
	place object stand & \textbf{24.7} & 23.7 & 19.7 & 15.7 & 8.7 & 7.0 \\
	press stapler & \textbf{31.0} & 29.0 & 28.3 & 22.3 & 16.7 & 13.3 \\
	beat block hammer & 43.3 & \textbf{44.3} & 43.7 & 35.0 & 26.3 & 8.3 \\
	click alarmclock & \textbf{30.0} & 24.0 & 21.3 & 19.3 & 21.3 & 21.7 \\
	place can basket & \textbf{23.0} & 16.7 & 18.3 & 15.3 & 4.3 & 4.3 \\
	dump bin bigbin & \textbf{43.7} & 38.7 & 33.7 & 36.7 & 34.3 & 29.0 \\
	put object cabinet & \textbf{26.3} & 22.3 & 20.3 & 15.0 & 18.3 & 20.0 \\
	scan object & \textbf{10.0} & 8.3 & 5.7 & 2.3 & 3.7 & 3.3 \\
	move playingcard away & \textbf{17.7} & 14.7 & 11.7 & 11.7 & 1.0 & 1.0 \\
	grab roller & 54.0 & \textbf{55.0} & 50.3 & 48.3 & 43.7 & 45.0 \\
	place bread skillet & \textbf{26.0} & 19.7 & 23.7 & 21.0 & 17.3 & 19.3 \\
	handover block & \textbf{32.3} & 29.7 & 28.3 & 27.7 & 14.3 & 20.3 \\
	move stapler pad & 8.0 & \textbf{9.0} & 2.0 & 3.7 & 0.3 & 0.3 \\
	place mouse pad & \textbf{8.3} & 7.3 & 6.7 & 4.3 & 0.7 & 0.3 \\
	place object scale & \textbf{7.7} & 7.0 & 6.7 & 3.7 & 1.0 & 0.7 \\
	handover mic & 40.7 & 42.3 & \textbf{43.0} & 37.0 & 20.7 & 21.3 \\
	place container plate & \textbf{72.0} & 70.7 & 70.7 & 69.0 & 30.0 & 29.7 \\
	click bell & \textbf{8.7} & 8.0 & 6.0 & 6.0 & 1.7 & 2.0 \\
	place a2b right & 6.0 & 9.0 & \textbf{9.7} & 3.7 & 1.3 & 1.7 \\
	move pillbottle pad & 13.7 & \textbf{15.3} & 8.0 & 11.3 & 4.3 & 4.0 \\
	move can pot & 34.3 & 32.7 & \textbf{36.0} & 32.3 & 13.3 & 12.0 \\
	place a2b left & 9.7 & 8.0 & \textbf{10.3} & 8.0 & 0.7 & 1.0 \\
	rotate qrcode & 19.0 & \textbf{19.3} & 17.0 & 18.3 & 3.7 & 0.0 \\
	place bread basket & 29.7 & 28.7 & \textbf{40.7} & 30.7 & 4.3 & 4.0 \\
	place shoe & 51.3 & \textbf{58.0} & 46.0 & 53.3 & 7.7 & 6.7 \\
	adjust bottle & 58.3 & \textbf{74.3} & 56.7 & 62.0 & 27.0 & 34.7 \\
	\midrule
	Average & 31.1 & 30.9 & 27.6 & 24.3 & 13.7 & 12.7 \\
	\bottomrule
\end{tabular}
\end{table}

\FloatBarrier
\section{Additional Results}
\label{app:more_results}

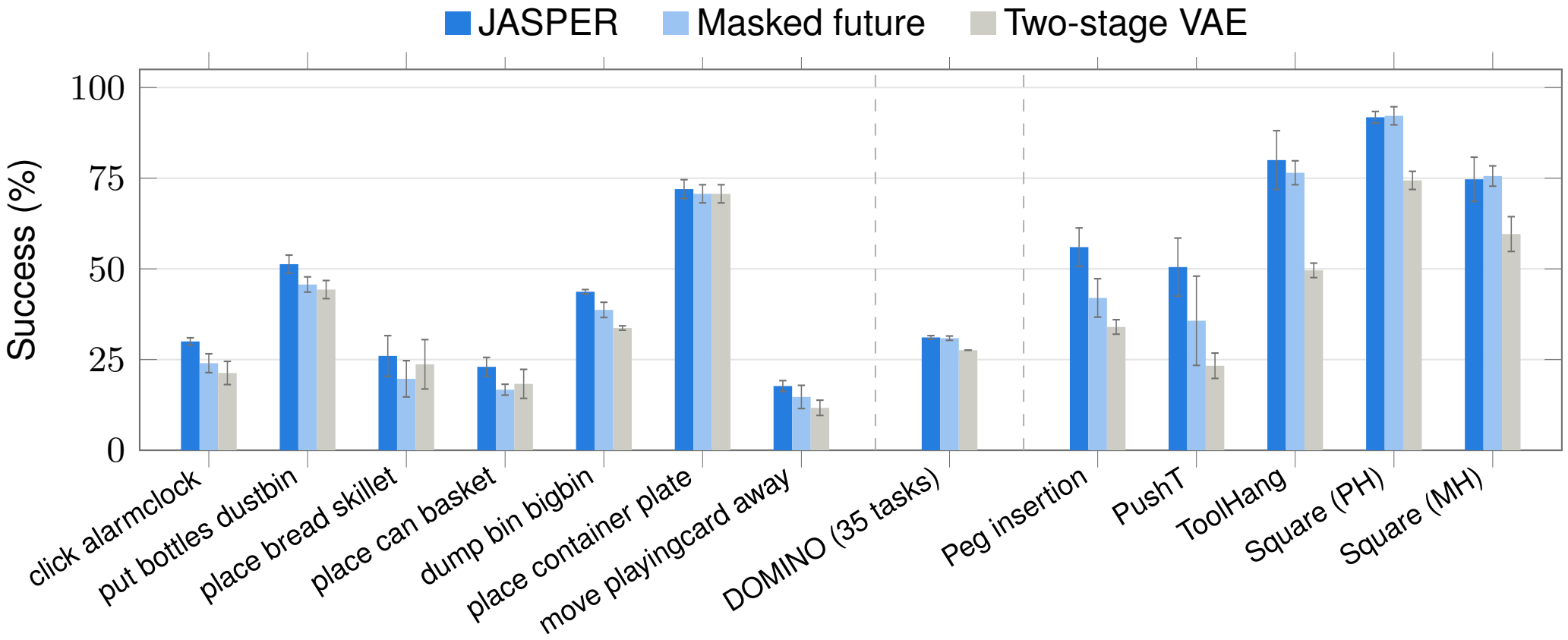
\begin{figure}[!htb]
	\centering
\begin{tikzpicture}
\begin{axis}[
	ybar=0pt, bar width=4.6pt, width=\linewidth, height=4.9cm,
	ymin=0, ymax=105, ytick={0,25,50,75,100}, ylabel={Success (\%)}, xmin=0.3, xmax=14.7,
	xtick={1,2,3,4,5,6,7,8.5,10,11,12,13,14}, xticklabels={{click alarmclock},{put bottles dustbin},{place bread skillet},{place can basket},{dump bin bigbin},{place container plate},{move playingcard away},{DOMINO (35 tasks)},{Peg insertion},{PushT},{ToolHang},{Square (PH)},{Square (MH)}}, x tick label style={font=\scriptsize\sffamily, rotate=32, anchor=east},
	ymajorgrids, grid style={black!10}, axis line style={black!55}, tick style={black!55},
	y tick label style={font=\footnotesize\sffamily}, ylabel style={font=\small\sffamily},
	legend style={at={(0.5,1.03)}, anchor=south, legend columns=3, draw=none, font=\footnotesize\sffamily, /tikz/every even column/.append style={column sep=9pt}},
	legend image code/.code={\draw[#1, draw=none] (0cm,-0.09cm) rectangle (0.22cm,0.11cm);},
	error bars/y dir=both, error bars/y explicit, error bars/error bar style={black!55, line width=0.3pt}, error bars/error mark options={black!55, rotate=90, mark size=0.9pt},
	extra x ticks={7.75, 9.25}, extra x tick labels={}, extra x tick style={grid=major, grid style={black!30, dashed}, tick style={draw=none}},
]
\addplot+[fill=jas, draw=none] coordinates {(1,30.0) +- (0,1.0) (2,51.3) +- (0,2.5) (3,26.0) +- (0,5.6) (4,23.0) +- (0,2.6) (5,43.7) +- (0,0.6) (6,72.0) +- (0,2.6) (7,17.7) +- (0,1.5) (8.5,31.1) +- (0,0.5) (10,56.0) +- (0,5.3) (11,50.5) +- (0,8.0) (12,80.0) +- (0,8.1) (13,91.8) +- (0,1.6) (14,74.7) +- (0,6.1)};
\addlegendentry{\method{}}
\addplot+[fill=jasL, draw=none] coordinates {(1,24.0) +- (0,2.6) (2,45.7) +- (0,2.1) (3,19.7) +- (0,5.0) (4,16.7) +- (0,1.5) (5,38.7) +- (0,2.1) (6,70.7) +- (0,2.5) (7,14.7) +- (0,3.2) (8.5,30.9) +- (0,0.6) (10,42.0) +- (0,5.3) (11,35.7) +- (0,12.3) (12,76.5) +- (0,3.3) (13,92.2) +- (0,2.5) (14,75.6) +- (0,2.8)};
\addlegendentry{Masked future}
\addplot+[fill=g2, draw=none] coordinates {(1,21.3) +- (0,3.2) (2,44.3) +- (0,2.5) (3,23.7) +- (0,6.8) (4,18.3) +- (0,4.0) (5,33.7) +- (0,0.6) (6,70.7) +- (0,2.5) (7,11.7) +- (0,2.1) (8.5,27.6) +- (0,0.0) (10,34.0) +- (0,2.0) (11,23.3) +- (0,3.5) (12,49.6) +- (0,2.0) (13,74.4) +- (0,2.5) (14,59.6) +- (0,4.8)};
\addlegendentry{Two-stage VAE}
\end{axis}
\end{tikzpicture}
	\caption{\textbf{Imagined futures and end-to-end representations.} \method{} against the variant whose policy cannot attend to the imagined future, and against the same predictor on a frozen VAE latent, for the rows of Table~\ref{tab:results}. Mean over training seeds; error bars show the sample standard deviation.}
	\label{fig:ablation}
\end{figure}

\begin{figure}[!htb]
	\centering
\begin{tikzpicture}
\begin{axis}[
	ybar=0pt, bar width=3.6pt, width=\linewidth, height=4.9cm,
	ymin=0, ymax=105, ytick={0,25,50,75,100}, ylabel={Success (\%)}, xmin=0.3, xmax=14.7,
	xtick={1,2,3,4,5,6,7,8.5,10,11,12,13,14}, xticklabels={{click alarmclock},{put bottles dustbin},{place bread skillet},{place can basket},{dump bin bigbin},{place container plate},{move playingcard away},{DOMINO (35 tasks)},{Peg insertion},{PushT},{ToolHang},{Square (PH)},{Square (MH)}}, x tick label style={font=\scriptsize\sffamily, rotate=32, anchor=east},
	ymajorgrids, grid style={black!10}, axis line style={black!55}, tick style={black!55},
	y tick label style={font=\footnotesize\sffamily}, ylabel style={font=\small\sffamily},
	legend style={at={(0.5,1.03)}, anchor=south, legend columns=4, draw=none, font=\footnotesize\sffamily, /tikz/every even column/.append style={column sep=9pt}},
	legend image code/.code={\draw[#1, draw=none] (0cm,-0.09cm) rectangle (0.22cm,0.11cm);},
	error bars/y dir=both, error bars/y explicit, error bars/error bar style={black!55, line width=0.3pt}, error bars/error mark options={black!55, rotate=90, mark size=0.9pt},
	extra x ticks={7.75, 9.25}, extra x tick labels={}, extra x tick style={grid=major, grid style={black!30, dashed}, tick style={draw=none}},
]
\addplot+[fill=jas, draw=none] coordinates {(1,30.0) +- (0,1.0) (2,51.3) +- (0,2.5) (3,26.0) +- (0,5.6) (4,23.0) +- (0,2.6) (5,43.7) +- (0,0.6) (6,72.0) +- (0,2.6) (7,17.7) +- (0,1.5) (8.5,31.1) +- (0,0.5) (10,56.0) +- (0,5.3) (11,50.5) +- (0,8.0) (12,80.0) +- (0,8.1) (13,91.8) +- (0,1.6) (14,74.7) +- (0,6.1)};
\addlegendentry{\method{}}
\addplot+[fill=g4, draw=none] coordinates {(1,19.3) +- (0,0.6) (2,33.3) +- (0,4.0) (3,21.0) +- (0,1.0) (4,15.3) +- (0,2.3) (5,36.7) +- (0,5.5) (6,69.0) +- (0,2.6) (7,11.7) +- (0,6.4) (8.5,24.3) +- (0,0.7) (10,58.0) +- (0,2.0) (11,37.7) +- (0,5.8) (12,76.2) +- (0,5.1) (13,91.1) +- (0,0.3) (14,70.9) +- (0,5.0)};
\addlegendentry{LeWAM}
\addplot+[fill=g1, draw=none] coordinates {(1,21.3) +- (0,2.1) (2,39.0) +- (0,5.6) (3,17.3) +- (0,3.2) (4,4.3) +- (0,5.9) (5,34.3) +- (0,2.5) (6,30.0) +- (0,4.4) (7,1.0) +- (0,1.0) (8.5,13.7) +- (0,0.7) (10,44.0) +- (0,5.3) (11,56.5) +- (0,7.5) (12,89.5) +- (0,3.7) (13,80.4) +- (0,3.4) (14,68.9) +- (0,3.9)};
\addlegendentry{DP (small)}
\addplot+[fill=g3, draw=none] coordinates {(1,21.7) +- (0,2.5) (2,39.0) +- (0,1.7) (3,19.3) +- (0,3.8) (4,4.3) +- (0,5.1) (5,29.0) +- (0,9.5) (6,29.7) +- (0,4.7) (7,1.0) +- (0,1.0) (8.5,12.7) +- (0,1.2) (10,52.0) +- (0,8.7) (11,58.3) +- (0,6.2) (12,83.6) +- (0,1.4) (13,85.1) +- (0,5.0) (14,73.1) +- (0,1.4)};
\addlegendentry{DP (full)}
\end{axis}
\end{tikzpicture}
	\caption{\textbf{Comparison with LeWAM and Diffusion Policy.} The rows of Table~\ref{tab:results}; mean over training seeds, error bars show the sample standard deviation.}
	\label{fig:results}
\end{figure}
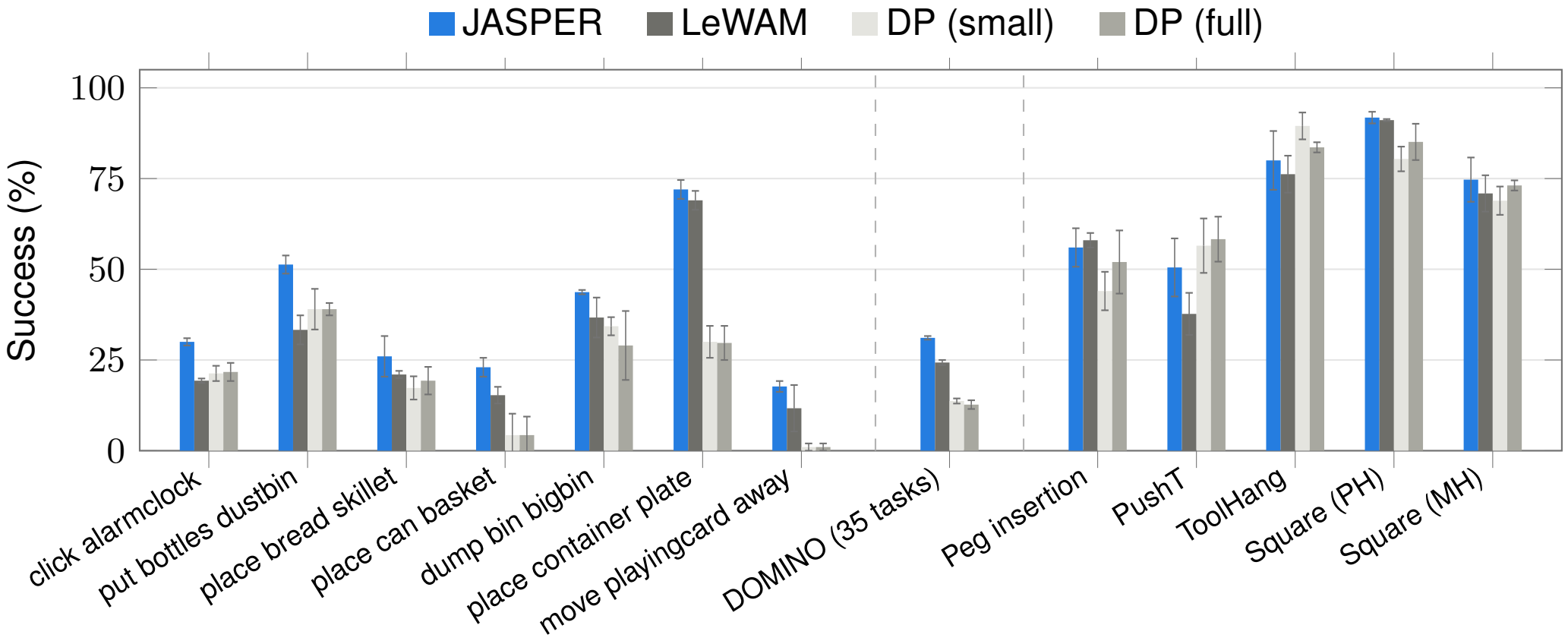

Figures~\ref{fig:ablation} and~\ref{fig:results} plot the rows of Table~\ref{tab:results}. The two subsections that follow give the full comparison with vision-language-action models and the study with unlabelled video that Section~\ref{sec:ablations} summarizes.

\subsection{Comparison with vision-language-action models on DOMINO}
\label{sec:vla}

DOMINO was introduced together with PUMA \citep{fang2026domino}, a vision-language-action model designed for dynamic manipulation, and $\pi_{0.5}$ \citep{black2025pi05} is among the strongest generalist baselines on it. Table~\ref{tab:vla} compares \method{} with both under the benchmark's protocol of 100 episodes for each of the 35 tasks. With 125M parameters, roughly 25 to 35 times fewer than these models, whose backbones have 3 to 4 billion parameters, and with no language model and no pretraining, \method{} reaches 31.1\%, against 32.1\% for the released PUMA checkpoint and 29.9\% for $\pi_{0.5}$ fine-tuned on DOMINO. A compact world-action model trained from scratch on the benchmark's demonstrations thus performs on par with vision-language-action models on dynamic manipulation.

\begin{table}[!htb]
	\caption{\textbf{DOMINO: comparison with vision-language-action models.} Average success (\%) over the 35 tasks, 100 episodes each. \method{}: mean of three training seeds.}
	\label{tab:vla}
	\centering
	\small
	\begin{tabular}{lccc}
		\toprule
		& \method{} (ours) & PUMA & $\pi_{0.5}$ \\
		\midrule
		Success (\%)   & 31.1 & 32.1 & 29.9 \\
		\bottomrule
	\end{tabular}
\end{table}

\FloatBarrier
\subsection{Learning from unlabelled video}
\label{sec:lowdata}

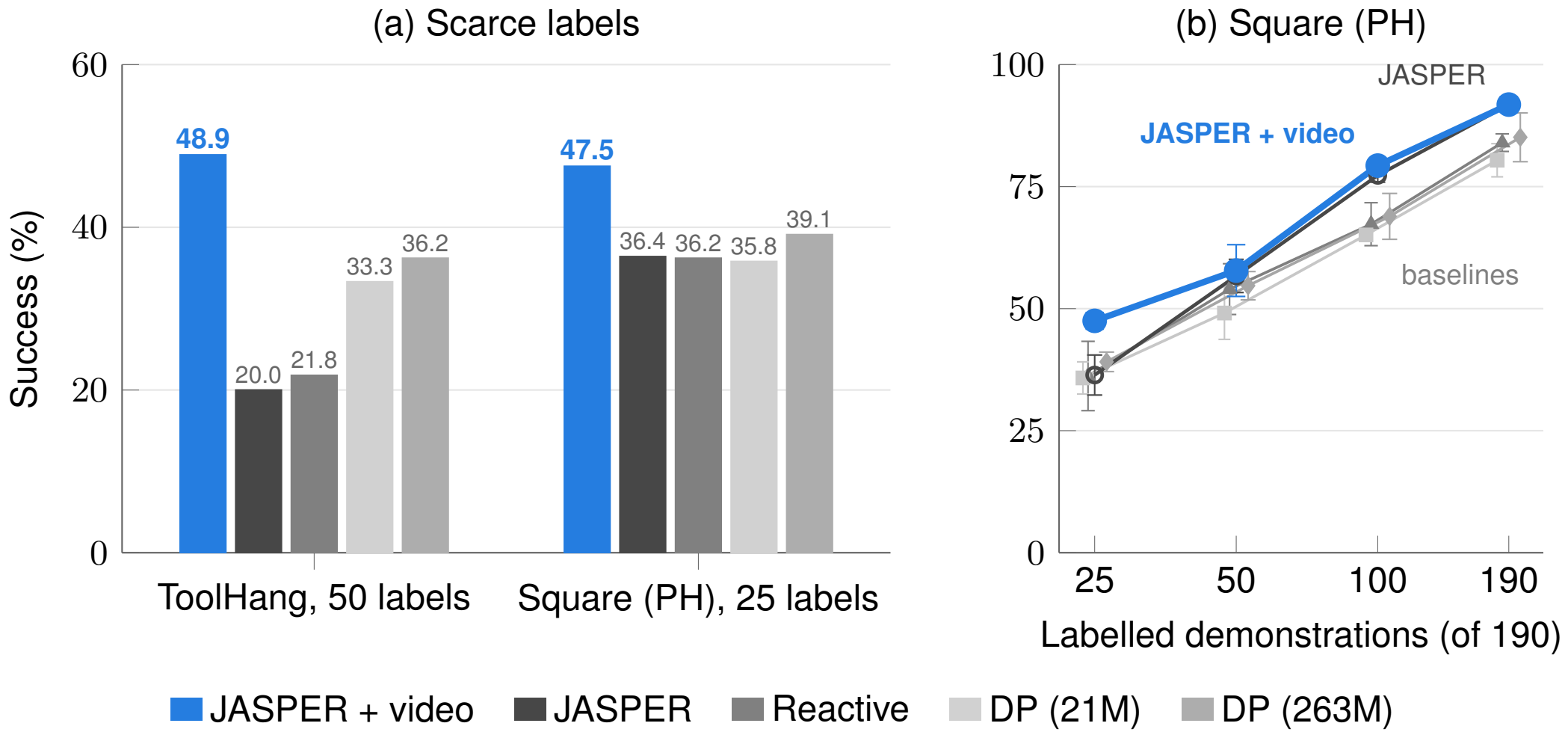
\begin{figure}[!htb]
	\centering
	\pgfplotsset{every axis/.append style={
		tick label style={font=\sffamily\footnotesize}, label style={font=\sffamily\footnotesize},
		axis x line*=bottom, axis y line*=left, axis line style={black!60}, tick style={black!60},
		ymajorgrids, grid style={black!10}}}
	\begin{tikzpicture}[baseline={(0,0)}]
	\begin{axis}[
		name=bars,
		ybar=2.5pt, bar width=11.5pt,
		width=0.6\linewidth, height=5.9cm,
		ymin=0, ymax=60, ytick={0,20,40,60},
		symbolic x coords={T,S}, xtick=data,
		xticklabels={{ToolHang, 50 labels},{Square (PH), 25 labels}},
		enlarge x limits=0.5,
		ylabel={Success (\%)},
		title={\sffamily\footnotesize (a) Scarce labels}, title style={yshift=-4pt},
		nodes near coords={\pgfmathprintnumber[fixed, fixed zerofill, precision=1, assume math mode=true]{\pgfplotspointmeta}}, nodes near coords style={font=\sffamily\tiny, text=black!60, inner sep=1.5pt},
		legend to name=lowleg, legend columns=5,
		legend style={font=\sffamily\footnotesize, draw=none, /tikz/every even column/.append style={column sep=8pt}},
		legend image code/.code={\draw[#1, draw=none] (0cm,-0.08cm) rectangle (0.28cm,0.12cm);},
	]
	\addplot[fill=jasperblue, draw=jasperblue, nodes near coords style={font=\sffamily\scriptsize\bfseries, text=jasperblue}] coordinates {(T,48.9) (S,47.5)};
	\addlegendentry{\method{} + video}
	\addplot[fill=black!72, draw=black!72] coordinates {(T,20.0) (S,36.4)};
	\addlegendentry{\method{}}
	\addplot[fill=black!50, draw=black!50] coordinates {(T,21.8) (S,36.2)};
	\addlegendentry{Reactive}
	\addplot[fill=black!18, draw=black!18] coordinates {(T,33.3) (S,35.8)};
	\addlegendentry{DP (21M)}
	\addplot[fill=black!32, draw=black!32] coordinates {(T,36.2) (S,39.1)};
	\addlegendentry{DP (263M)}
	\end{axis}
	\end{tikzpicture}\hfill
	\begin{tikzpicture}[baseline={(0,0)}]
	\begin{axis}[
		width=0.42\linewidth, height=5.9cm,
		xmode=log, log basis x=2,
		xmin=21, xmax=225, ymin=0, ymax=100, ytick={0,25,50,75,100},
		xtick={25,50,100,190}, xticklabels={25,50,100,190},
		minor tick style={draw=none},
		xlabel={Labelled demonstrations (of 190)},
		title={\sffamily\footnotesize (b) Square (PH)}, title style={yshift=-4pt},
		error bars/y dir=both, error bars/y explicit,
		error bars/error bar style={line width=0.4pt},
		clip=false,
	]
	\addplot+[color=black!50, solid, mark=triangle*, mark size=1.7pt, line width=0.7pt, mark options={solid, fill=black!50}]
		coordinates {(24.2,36.2) +- (0,7.1) (48.4,54.0) +- (0,5.2) (96.8,67.3) +- (0,4.4) (184,84.0) +- (0,1.8)};
	\addplot+[color=black!22, solid, mark=square*, mark size=1.5pt, line width=0.7pt, mark options={solid, fill=black!22}]
		coordinates {(23.6,35.8) +- (0,3.3) (47.2,49.1) +- (0,5.4) (94.4,65.1) +- (0,0.8) (179.5,80.4) +- (0,3.4)};
	\addplot+[color=black!35, solid, mark=diamond*, mark size=1.9pt, line width=0.7pt, mark options={solid, fill=black!35}]
		coordinates {(26.5,39.1) +- (0,2.0) (53,54.7) +- (0,2.9) (106,68.9) +- (0,4.7) (201,85.1) +- (0,5.0)};
	\addplot+[color=black!72, solid, mark=o, mark size=1.9pt, line width=0.9pt, mark options={solid}]
		coordinates {(25,36.4) +- (0,4.1) (50,56.7) +- (0,3.4) (100,77.3) +- (0,1.4) (190,91.8) +- (0,1.6)};
	\addplot+[color=jasperblue, solid, mark=*, mark size=2.3pt, line width=1.6pt, mark options={solid, fill=jasperblue}]
		coordinates {(25,47.5) +- (0,1.7) (50,57.8) +- (0,5.3) (100,79.3) +- (0,1.4) (190,91.8) +- (0,1.6)};
	\node[font=\sffamily\scriptsize\bfseries, text=jasperblue, anchor=south east] at (axis cs:96,81) {\method{} + video};
	\node[font=\sffamily\scriptsize, text=black!72, anchor=south east] at (axis cs:182,93) {\method{}};
	\node[font=\sffamily\scriptsize, text=black!50, anchor=north west] at (axis cs:105,62) {baselines};
	\end{axis}
	\end{tikzpicture}

	\vspace{2pt}
	\pgfplotslegendfromname{lowleg}
	\caption{\textbf{\method{} turns unlabelled video into success when demonstrations are scarce.} (a) With 50 labelled demonstrations on ToolHang and 25 on Square (PH), training the action-unconditioned future predictor on the task's remaining episodes, used as video without action labels, lifts \method{} far above every model trained on the labelled episodes. (b) On Square (PH) a \method{} model has the highest mean at every number of labels; at 190 every episode is labelled, so the two \method{} curves meet. Means over three training seeds; error bars in (b) are the sample s.d., and the baselines are offset slightly along the horizontal axis for legibility. Colours are shared between the panels.}
	\label{fig:lowdata}
\end{figure}

\begin{table}[!htb]
	\caption{\textbf{Scarce labels: success (\%) with $N$ labelled demonstrations.} With 50 labels on ToolHang and 25 on Square (PH), \method{} trained with the unlabelled video of the remaining episodes is ahead of every model trained on the labelled episodes. On Square (PH) it has the highest mean at every $N$. Mean $\pm$ sample s.d.\ over three training seeds. Bold: highest mean in the row. At $N = 190$ every episode is labelled, so the video arm coincides with \method{}.}
	\label{tab:lowdata}
	\centering
	\small
	\setlength{\tabcolsep}{4pt}
	\begin{tabular}{lccccc}
		\toprule
		Task, $N$ labelled & \method{} + video & \method{} & Reactive & DP (21M) & DP (263M) \\
		\midrule
		ToolHang, 50      & \textbf{48.9} \sd{3.4} & 20.0 \sd{2.3} & 21.8 \sd{5.0} & 33.3 \sd{4.0} & 36.2 \sd{7.9} \\
		\midrule
		Square (PH), 25   & \textbf{47.5} \sd{1.7} & 36.4 \sd{4.1} & 36.2 \sd{7.1} & 35.8 \sd{3.3} & 39.1 \sd{2.0} \\
		Square (PH), 50   & \textbf{57.8} \sd{5.3} & 56.7 \sd{3.4} & 54.0 \sd{5.2} & 49.1 \sd{5.4} & 54.7 \sd{2.9} \\
		Square (PH), 100  & \textbf{79.3} \sd{1.4} & 77.3 \sd{1.4} & 67.3 \sd{4.4} & 65.1 \sd{0.8} & 68.9 \sd{4.7} \\
		Square (PH), 190  & \textbf{91.8} \sd{1.6} & \textbf{91.8} \sd{1.6} & 84.0 \sd{1.8} & 80.4 \sd{3.4} & 85.1 \sd{5.0} \\
		\bottomrule
	\end{tabular}
\end{table}

Because the future predictor takes no action input, \method{} can learn from episodes that carry no action labels, which neither a reactive policy nor an action-conditioned world model can use. Each task provides 200 demonstrations, of which we hold out 10 for validation, leaving 190 training episodes. We keep the action labels of only $N$ of these and treat the remaining $190 - N$ episodes as unlabelled video of the task: their frames are available and their actions are never read. \emph{\method{} + video} trains its future loss and regularizers on all 190 episodes and its action loss on the $N$ labelled ones. All other models, \method{} itself, the reactive policy of Section~\ref{sec:ablations} and both Diffusion Policies, train on the $N$ labelled episodes, with the same number of gradient updates.

The effect is large (Figure~\ref{fig:lowdata}, Table~\ref{tab:lowdata}). With 50 labelled demonstrations on ToolHang, the video more than doubles the success of \method{}, from 20.0\% to 48.9\%, and places it well above the best model trained on the labelled episodes, the 263M-parameter Diffusion Policy at 36.2\%. With 25 labelled demonstrations on Square (PH), it adds 11 points, from 36.4\% to 47.5\%, against 39.1\% for the best Diffusion Policy, and every seed of \method{} + video is above every seed of every other method. Without the video, \method{} is no better than the reactive policy or Diffusion Policy at these label counts, so the gain is due to the video.

On Square (PH), \method{} has the highest mean at every number of labels. As labels grow, future prediction on the labelled episodes increasingly does what the video did: with 100 labels both \method{} models are about ten points above the reactive policy and both Diffusion Policies (77.3\% and 79.3\% against 65.1\% to 68.9\%), and with all 190 episodes labelled \method{} reaches 91.8\%.

\FloatBarrier
\section{Details of the Ablations}
\label{app:ablations}

\paragraph{Variants.}
Each row of Table~\ref{tab:ablations} is the final model with one switch changed. \emph{No clean-latent loss reweighting}: the weight $3(1-\tau)^2$ is replaced by 1. \emph{No noised-input stop-gradient}: the noisy future input is built from the live encoder output. \emph{No future stream}: the future tokens use the weights of the history stream. \emph{No one-way mask}: the future tokens also attend to the action tokens. \emph{No future prediction}: the reactive policy of Appendix~\ref{app:exp_details}. \emph{No motion-difference loss}: $\mathcal{L}_{\mathrm{diff}}$ is removed.

\paragraph{Accuracy of the imagined future.}
On ToolHang, removing the stop-gradient or the one-way mask leaves success unchanged within the seed spread, but it degrades the imagined future: a linear probe reads the simulator state from the imagined latent with $R^2 = 0.75$--$0.77$ for the full model, and with 0.54--0.62 without either component. For the end-effector alone, the probe on the imagined latent of the full model gives 0.96, against 0.99 on the real future latent.

\paragraph{Reactive policy on Square.}
\phantomsection\label{app:reactive}%
The reactive policy reaches 84.0\% on Square (PH) and 71.8\% on Square (MH), against 91.8\% and 74.7\% for \method{}.

\paragraph{The policy follows the content of the imagined future.}
\phantomsection\label{app:use}%
We take one ToolHang model with a closed-loop success of 80.7\% and keep its future tokens at their initial noise for all Euler steps: success falls to 1.3\%. Table~\ref{tab:swap} compares predicted and demonstrated actions on held-out demonstrations while we change what the future tokens contain. The real future gives the lowest error, and the model's own imagined future is next. Without a future the error rises, and with the future of another episode it is highest: the policy follows the future it is given.

\begin{table}[!htb]
	\caption{\textbf{What the action tokens read (ToolHang, one model).} \emph{Open-loop} action error by content of the future tokens: predicted actions are compared with held-out demonstrations and nothing is executed (MSE on the first 5 actions, standardized). The real future is best and a wrong future is worst.}
	\label{tab:swap}
	\centering
	\begin{tabular}{lc}
		\toprule
		Content of the future tokens & Action error $\downarrow$ \\
		\midrule
		Real future, noised to the flow time & 0.198 \\
		Own imagined future (normal inference) & 0.230 \\
		Future tokens masked from attention & 0.262 \\
		Noise (never denoised) & 0.266 \\
		Future of another episode & 0.323 \\
		\bottomrule
	\end{tabular}
\end{table}

\FloatBarrier
\section{Why the Naive Future Loss Rewards Shrinking: A One-Dimensional Analysis}
\label{app:toy}

This appendix supports Section~\ref{sec:collapse} with a calculation in an idealized model. It is not a description of the full network.

\paragraph{Model.}
We call the gradient of the loss with respect to the scale $\sigma$ of an unpredictable direction the \emph{pull} toward collapse; the best achievable loss is the loss floor of Section~\ref{sec:collapse}. Consider one coordinate of the future latent that is independent of the history, $x = \sigma\,u$ with $u \sim \mathcal{N}(0, 1)$; the encoder sets the scale $\sigma$. Let $\epsilon \sim \mathcal{N}(0, 1)$, $x^{\tau} = (1 - \tau)\,\epsilon + \tau\,x$ and $v = x - \epsilon$. The best prediction of $v$ can only use $x^{\tau}$. Since $(v, x^{\tau})$ is jointly Gaussian, it is linear, $\hat{v} = c\,x^{\tau}$ with $c = \operatorname{Cov}(v, x^{\tau}) / \operatorname{Var}(x^{\tau})$, and its error is
\begin{equation}
	\operatorname{Var}(v \mid x^{\tau})
	= (\sigma^2 + 1) - \frac{\big(\tau \sigma^2 - (1 - \tau)\big)^2}{\tau^2 \sigma^2 + (1 - \tau)^2}
	= \frac{\sigma^2}{\tau^2 \sigma^2 + (1 - \tau)^2} .
	\label{eq:condvar}
\end{equation}
At $\tau = 0$ this is $\sigma^2$; at $\tau = 1$ it is 1 for any $\sigma  > 0$.

\paragraph{Best achievable loss.}
With $r = 1 - \tau$ and uniform $\tau$, the naive future loss has the optimum
\begin{equation}
	L_v(\sigma) = \int_0^1 \frac{\sigma^2}{(1 - r)^2 \sigma^2 + r^2}\, dr = \sigma\,\big[\arctan(1/\sigma) + \arctan(\sigma)\big] = \frac{\pi}{2}\, \sigma  ,
\end{equation}
exactly linear in $\sigma$. For small $\sigma$ the integrand is close to 1 on a window of width about $\sigma$ next to $r = 0$, and this window gives the linear term. With the weight $3r^2$ the optimum is
\begin{equation}
	L_x(\sigma) = \int_0^1 \frac{3\,r^2 \sigma^2}{(1 - r)^2 \sigma^2 + r^2}\, dr \;\le\; 3 \sigma^2 ,
\end{equation}
quadratic in $\sigma$, as for a regression loss, whose optimum on this coordinate is $\sigma^2$.

\paragraph{The pull on $\sigma$, by gradient path.}
With the predictor at its optimum, the derivative $dL/d\sigma$ of the optimal loss is the gradient that the encoder receives through \emph{both} paths, the target and the noised input. Through the target alone (the input held fixed, as with the stop-gradient), the gradient is $-2\,\mathbb{E}[(\hat{v} - v)\,u] = 2 \sigma\,(1 - c\,\tau)$, which gives
\begin{equation}
	g_{\text{target}}(\sigma) = \int_0^1 w(r)\, \frac{2\, \sigma\, r}{(1 - r)^2 \sigma^2 + r^2}\, dr .
\end{equation}
Table~\ref{tab:pull} lists the four cases. The entries for the naive future loss with both paths ($\pi/2$) and the bound $L_x \le 3 \sigma^2$ are exact; the others are leading-order behavior for small $\sigma$. The stop-gradient entries are not derivatives of a loss; they are the update direction that the encoder receives.

\begin{table}[!htb]
	\caption{\textbf{Pull toward $\sigma  \to 0$ in the one-dimensional model}: gradient of the loss with respect to the scale $\sigma$ of an unpredictable coordinate, for small $\sigma$. Only the loss with neither change (top left) has a pull that does not fade. For comparison, a regression loss gives $2\sigma$.}
	\label{tab:pull}
	\centering
	\small
	\begin{tabular}{lcc}
		\toprule
		& Target and input paths & Target path only (stop-gradient) \\
		\midrule
		No reweighting, $w = 1$ & $\pi/2$ (constant) & $\approx 2\,\sigma  \ln(1/\sigma)$ \\
		Clean-latent loss reweighting, $w = 3r^2$ & $\approx 6\,\sigma$ & $\approx 3\,\sigma$ \\
		\bottomrule
	\end{tabular}
\end{table}

\paragraph{Reading.}
In this model the constant pull of the naive future loss is carried by the path through the noised input. Either change alone makes the pull vanish as $\sigma  \to 0$: the stop-gradient removes the input path, and the reweighting removes the window near $\tau = 1$. With the stop-gradient alone the pull fades, though more slowly than for a regression loss ($2 \sigma  \ln(1/\sigma)$ exceeds $2\sigma$ for small $\sigma$). With both, the pull is $3\sigma$, the shape of a regression loss. This agrees in direction with the development runs of Table~\ref{tab:collapse} (rank 4.0 with neither change, 11.7 and about 8.8 with one, 13.7 with both) and with the observation that removing a single change from the final model does not collapse it. The calculation ignores the predictable part of the latent, the coupling between coordinates, the regularizer and the finite capacity of the network. We use it as an explanation of the direction of the effect, not as a proof.

\FloatBarrier
\section{Limitations and Broader Impact}
\label{app:limitations}

\paragraph{Limitations and future work.}
Although the future predictor of \method{} is action-unconditioned, training still relies on actions: the action loss on demonstrations is part of the objective and shapes the representation together with the future loss. \method{} therefore cannot yet be trained on action-free video alone, which is what allows large video models to scale. Appendix~\ref{sec:lowdata} takes a first step, training the future loss on unlabelled episodes while the action loss uses a small labelled set. Removing the dependence on action labels during training, and scaling \method{} to large collections of unlabelled video, is the main direction of our future work.

\paragraph{Broader impact.}
A policy that imagines the future before it acts exposes its intent: at every step \method{} produces the future it expects together with the actions that realize it, and the policy follows that imagined future (Appendix~\ref{app:use}). This preview could be inspected before the actions are executed, for example by reading the predicted state from the imagined latent, and execution could be stopped when the imagined outcome is unsafe. We see this as a possible route to safer robot policies. We have not evaluated such monitoring in this work, and deployment on physical robots still requires safety validation.

\newpage
\section*{ICWM Paper Checklist}

\begin{enumerate}

\item {\bf Claims}
    \item[] Question: Do the main claims made in the abstract and introduction accurately reflect the paper's contributions and scope?
    \item[] Answer: \answerYes{}
    \item[] Justification: The abstract and introduction state the three contributions, which Sections~\ref{sec:results} and~\ref{sec:ablations} support with the results of Table~\ref{tab:results}, Figure~\ref{fig:margin} and Table~\ref{tab:ablations}.

\item {\bf Limitations}
    \item[] Question: Does the paper discuss the limitations of the work performed by the authors?
    \item[] Answer: \answerYes{}
    \item[] Justification: Appendix~\ref{app:limitations} discusses the main limitation: training still relies on action labels through the action loss, which prevents scaling to action-free video alone.

\item {\bf Theory assumptions and proofs}
    \item[] Question: For each theoretical result, does the paper provide the full set of assumptions and a complete (and correct) proof?
    \item[] Answer: \answerYes{}
    \item[] Justification: The paper has one analytical result, the loss floor of flow matching on an unpredictable feature. Its idealized one-dimensional model, assumptions and full derivation are given in Appendix~\ref{app:toy}.

    \item {\bf Experimental result reproducibility}
    \item[] Question: Does the paper fully disclose all the information needed to reproduce the main experimental results of the paper to the extent that it affects the main claims and/or conclusions of the paper (regardless of whether the code and data are provided or not)?
    \item[] Answer: \answerYes{}
    \item[] Justification: Appendices~\ref{app:method_details}, \ref{app:implementation} and~\ref{app:exp_details} give the architecture, all hyper-parameters and loss weights, the datasets and the evaluation protocol of every benchmark.
    \item[] Guidelines:
    \begin{itemize}
        \item The answer NA means that the paper does not include experiments.
        \item If the paper includes experiments, a No answer to this question will not be perceived well by the reviewers: Making the paper reproducible is important, regardless of whether the code and data are provided or not.
        \item If the contribution is a dataset and/or model, the authors should describe the steps taken to make their results reproducible or verifiable. 
        \item Depending on the contribution, reproducibility can be accomplished in various ways. For example, if the contribution is a novel architecture, describing the architecture fully might suffice, or if the contribution is a specific model and empirical evaluation, it may be necessary to either make it possible for others to replicate the model with the same dataset, or provide access to the model. In general. releasing code and data is often one good way to accomplish this, but reproducibility can also be provided via detailed instructions for how to replicate the results, access to a hosted model (e.g., in the case of a large language model), releasing of a model checkpoint, or other means that are appropriate to the research performed.
        \item While ICWM does not require releasing code, the conference does require all submissions to provide some reasonable avenue for reproducibility, which may depend on the nature of the contribution. For example
        \begin{enumerate}
            \item If the contribution is primarily a new algorithm, the paper should make it clear how to reproduce that algorithm.
            \item If the contribution is primarily a new model architecture, the paper should describe the architecture clearly and fully.
            \item If the contribution is a new model (e.g., a large language model), then there should either be a way to access this model for reproducing the results or a way to reproduce the model (e.g., with an open-source dataset or instructions for how to construct the dataset).
            \item We recognize that reproducibility may be tricky in some cases, in which case authors are welcome to describe the particular way they provide for reproducibility. In the case of closed-source models, it may be that access to the model is limited in some way (e.g., to registered users), but it should be possible for other researchers to have some path to reproducing or verifying the results.
        \end{enumerate}
    \end{itemize}

\item {\bf Open access to data and code}
    \item[] Question: Does the paper provide open access to the data and code, with sufficient instructions to faithfully reproduce the main experimental results, as described in supplemental material?
    \item[] Answer: \answerNo{}
    \item[] Justification: The code is not released with the submission. All benchmarks are public (Appendix~\ref{app:exp_details}), and the appendices give the details needed to reimplement the method and the evaluation.
    \item[] Guidelines:
    \begin{itemize}
        \item The answer NA means that paper does not include experiments requiring code.
        \item Please see the ICWM code and data submission guidelines (as published by the ICWM organizers) for more details.
        \item While we encourage the release of code and data, we understand that this might not be possible, so “No” is an acceptable answer. Papers cannot be rejected simply for not including code, unless this is central to the contribution (e.g., for a new open-source benchmark).
        \item The instructions should contain the exact command and environment needed to run to reproduce the results. See the ICWM code and data submission guidelines for more details.
        \item The authors should provide instructions on data access and preparation, including how to access the raw data, preprocessed data, intermediate data, and generated data, etc.
        \item The authors should provide scripts to reproduce all experimental results for the new proposed method and baselines. If only a subset of experiments are reproducible, they should state which ones are omitted from the script and why.
        \item Providing as much information as possible in supplemental material (appended to the paper) is recommended, but including URLs to data and code is permitted.
    \end{itemize}

\item {\bf Experimental setting/details}
    \item[] Question: Does the paper specify all the training and test details (e.g., data splits, hyperparameters, how they were chosen, type of optimizer, etc.) necessary to understand the results?
    \item[] Answer: \answerYes{}
    \item[] Justification: Section~\ref{sec:setup} and Appendices~\ref{app:implementation} and~\ref{app:exp_details} specify the data splits, hyper-parameters, how the loss weights were chosen (Appendix~\ref{app:symbols}), the optimizer and the evaluation episodes.

\item {\bf Experiment statistical significance}
    \item[] Question: Does the paper report error bars suitably and correctly defined or other appropriate information about the statistical significance of the experiments?
    \item[] Answer: \answerYes{}
    \item[] Justification: Table~\ref{tab:results} reports the mean and sample standard deviation over three training seeds, Table~\ref{tab:ablations} marks the differences that lie inside the seed spread, and Appendix~\ref{app:exp_details} gives the number of evaluation episodes per model.

\item {\bf Experiments compute resources}
    \item[] Question: For each experiment, does the paper provide sufficient information on the computer resources (type of compute workers, memory, time of execution) needed to reproduce the experiments?
    \item[] Answer: \answerYes{}
    \item[] Justification: Appendix~\ref{app:implementation} gives the GPU type, GPU count and training time of the single-task and DOMINO models and the cost of a DOMINO evaluation, and notes that the full project used more compute than the reported runs.
    
\item {\bf Code of ethics}
    \item[] Question: Does the research conducted in the paper conform, in every respect, with the ICWM Code of Ethics (as published by the ICWM organizers)?
    \item[] Answer: \answerYes{}
    \item[] Justification: The work uses public simulation benchmarks only, and involves no human subjects and no personal data.
    \item[] Guidelines:
    \begin{itemize}
        \item The answer NA means that the authors have not reviewed the ICWM Code of Ethics.
        \item If the authors answer No, they should explain the special circumstances that require a deviation from the Code of Ethics.
    \end{itemize}

\item {\bf Broader impacts}
    \item[] Question: Does the paper discuss both potential positive societal impacts and negative societal impacts of the work performed?
    \item[] Answer: \answerYes{}
    \item[] Justification: Appendix~\ref{app:limitations} discusses the broader impact: an imagined future that can be inspected before the actions are executed is a possible route to safer robot policies.
    
\item {\bf Safeguards}
    \item[] Question: Does the paper describe safeguards that have been put in place for responsible release of data or models that have a high risk for misuse (e.g., pretrained language models, image generators, or scraped datasets)?
    \item[] Answer: \answerNA{}
    \item[] Justification: The paper releases no data or models with a high risk of misuse.

\item {\bf Licenses for existing assets}
    \item[] Question: Are the creators or original owners of assets (e.g., code, data, models), used in the paper, properly credited and are the license and terms of use explicitly mentioned and properly respected?
    \item[] Answer: \answerYes{}
    \item[] Justification: All benchmarks and baselines are cited, and the licences of the benchmarks are listed in Appendix~\ref{app:exp_details}.

\item {\bf New assets}
    \item[] Question: Are new assets introduced in the paper well documented and is the documentation provided alongside the assets?
    \item[] Answer: \answerNA{}
    \item[] Justification: The paper does not release new assets.
    \item[] Guidelines:
    \begin{itemize}
        \item The answer NA means that the paper does not release new assets.
        \item Researchers should communicate the details of the dataset/code/model as part of their submissions via structured templates. This includes details about training, license, limitations, etc. 
        \item The paper should discuss whether and how consent was obtained from people whose asset is used.
    \end{itemize}

\item {\bf Crowdsourcing and research with human subjects}
    \item[] Question: For crowdsourcing experiments and research with human subjects, does the paper include the full text of instructions given to participants and screenshots, if applicable, as well as details about compensation (if any)? 
    \item[] Answer: \answerNA{}
    \item[] Justification: The paper involves neither crowdsourcing nor research with human subjects.
    \item[] Guidelines:
    \begin{itemize}
        \item The answer NA means that the paper does not involve crowdsourcing nor research with human subjects.
        \item Including this information in the supplemental material is fine, but if the main contribution of the paper involves human subjects, then as much detail as possible should be included in the main paper. 
        \item According to the ICWM Code of Ethics, workers involved in data collection, curation, or other labor should be paid at least the minimum wage in the country of the data collector. 
    \end{itemize}

\item {\bf Institutional review board (IRB) approvals or equivalent for research with human subjects}
    \item[] Question: Does the paper describe potential risks incurred by study participants, whether such risks were disclosed to the subjects, and whether Institutional Review Board (IRB) approvals (or an equivalent approval/review based on the requirements of your country or institution) were obtained?
    \item[] Answer: \answerNA{}
    \item[] Justification: The paper involves neither crowdsourcing nor research with human subjects.
    \item[] Guidelines:
    \begin{itemize}
        \item The answer NA means that the paper does not involve crowdsourcing nor research with human subjects.
        \item Depending on the country in which research is conducted, IRB approval (or equivalent) may be required for any human subjects research. If you obtained IRB approval, you should clearly state this in the paper. 
        \item We recognize that the procedures for this may vary significantly between institutions and locations, and we expect authors to adhere to the ICWM Code of Ethics and the guidelines for their institution. 
    \end{itemize}

\end{enumerate}

\end{document}